%% file: main.tex
\documentclass[journal,twoside,web]{ieeecolor}
\usepackage{generic}
\input{preamble}

\makeatletter
\def\ps@submittedpreprint{%
  \ps@empty
  \def\@oddhead{\parbox{\textwidth}{\centering\sffamily\footnotesize
    This work has been submitted to the IEEE for possible publication.\\
    Copyright may be transferred without notice, after which this version may no longer be accessible.}}%
  \let\@evenhead\@oddhead}
\makeatother
\begin{document}

\title{RadarLRP---Part~I: Indoor Positioning with Active Radar Sensing and Passive Reflectors}
\author{Sven Hinderer\textsuperscript{\orcidlink{0009-0008-5230-3034}} and Bin Yang\textsuperscript{\orcidlink{0000-0002-8322-117X}}, \IEEEmembership{Senior Member, IEEE}
\thanks{The authors are with the Institute of Signal Processing and System Theory, University of Stuttgart, Stuttgart, Germany (corresponding author: Sven Hinderer, e-mail: sven.hinderer@iss.uni-stuttgart.de).}}

\markboth{}
{Hinderer and Yang: RadarLRP---Part~I: Indoor Positioning with Active Radar Sensing and Passive Reflectors}

\maketitle
\thispagestyle{submittedpreprint}

\begin{abstract}
The growing number of indoor applications for autonomous mobile robots has increased the demand for robust, low-cost indoor positioning systems with decimeter-to-centimeter accuracy.
Ultra-wideband technology is widely used for this purpose, but hardware, infrastructure, and deployment costs are high.
In this two-part article, we present RadarLRP, an indoor positioning system in which an active, single-channel, low-cost millimeter-wave chirp-sequence radar on the robot senses passive radar retro-reflectors at known positions on the ceiling, which we refer to as local reference points.
Since these low-cost passive reflectors have no unique IDs, positioning with RadarLRP is ambiguous. Part~II optimizes the reflector placement to reduce the ambiguity and enhance the localization accuracy while keeping the infrastructure cost, i.e., the number of reflectors, low.
In Part~I, we propose a radar processing chain that detects the reflectors in range-Doppler maps and a particle filter that resolves the ambiguity over time and estimates the robot position from the detected reflectors and odometry.
We calibrate a raytracing-based baseband simulator with real indoor radar data and use it for controlled localization experiments.
Finally, we build a RadarLRP prototype and measure its positioning accuracy in a small laboratory at radar bandwidths of 1, 2, and \SI{4}{GHz}, i.e., range resolutions of 15, 7.5, and \SI{3.75}{cm}.
Once the particle filter has resolved the global ambiguity at the beginning of a robot tour, RadarLRP achieves median 2D positioning errors between \SI{1.00}{cm} at \SI{4}{GHz} and \SI{3.30}{cm} at \SI{1}{GHz}.
\end{abstract}

\glsresetall
\section{Introduction}
\label{sec:intro}

\Gls{GNSS} signals are strongly attenuated by walls and cannot provide accurate indoor positioning.
Researchers have proposed a wide range of dedicated \glspl{IPS} to meet different requirements for system cost, accuracy, robustness, update rate, etc. \cite{review_indoor_pos_habil, review_indoor_loc, indoor_pos_review_2019, ips_review_2020}.

\Glspl{AMR} typically combine data from multiple sensors.
\Glspl{IMU} or wheel encoders track relative motion precisely at high rates over short periods, but their estimates drift over time.
Measurements from radars and cameras can provide absolute position updates at lower rates.

Many AMR navigation tasks require low dm to cm accuracy. Low-cost camera-based systems can deliver such accuracy \cite{cv_loc_survey, icar25}. For instance, Amazon Robotics' Hercules AMR navigates by reading a grid of encoded floor markers with a downward-facing camera \cite{amazon_hercules}.
 Camera-based systems are not always viable due to security, privacy, or environmental constraints, such as illumination conditions.

Systems based on \gls{RF} signals can overcome some of the camera limitations. Wi-Fi and \gls{BLE} are widely available, but generally do not provide the required accuracy for most AMR navigation tasks \cite{review_indoor_pos_habil, review_indoor_loc, indoor_pos_review_2019, ips_review_2020}. Hence, \gls{UWB} is usually employed for accurate \gls{RF}-based localization. Its high accuracy results from the transmission of very short, low-power pulses of high bandwidth $B$, usually around \SI{500}{MHz}, between \gls{UWB} tags and anchors. Localization is commonly performed with the \gls{TOA} between individual tags and anchors, or with \gls{TDOA}. \gls{TDOA} scales better for large deployments, but requires precise anchor synchronization. 

Since UWB shares its frequency spectrum with other communication systems, regulatory power constraints limit its signal detectability and ranging accuracy \cite{uwb_book}. Consequently, large areas may require many anchors, each of which must be accurately installed and, for \gls{TDOA}-based systems, precisely synchronized. This increases installation and maintenance costs and limits the scalability of \gls{UWB}-based systems \cite{review_indoor_pos_habil}.
Like other indoor \gls{RF} systems, \gls{UWB} is affected by environmental changes, interference, multi-path, and \gls{NLOS} conditions \cite{uwb_perspective_2005,review_uwb}.

\Gls{FMCW} radar provides an alternative to pulse-based \gls{UWB}.
In addition to range, \gls{FMCW} radars can measure relative velocity, resulting in a 2D \gls{rD} map.
As opposed to short pulses, such radars emit continuous chirps.
\Gls{CS} radar, as used in our work, is a form of \gls{FMCW} radar that transmits continuous trains of steep chirps.
Steep chirps reduce the influence of Doppler shifts on range estimation.
The long coherent processing time improves the \gls{SNR}.
At millimeter wavelengths, \gls{FMCW} radar can use bandwidths of several gigahertz for high range resolution and multi-path suppression.
The radar signal processing, however, is done in the much narrower baseband.
Localization and other sensing applications in the \gls{ISM} bands at millimeter wavelengths have increased in popularity \cite{mm_review}.
Besides offering large bandwidth and short wavelength to improve the positioning accuracy, those bands enable relatively high transmit power and compact \gls{RF} sensors.

Despite large advancements in indoor localization technologies and \gls{RF} hardware, a low-cost, low-power, scalable \gls{RF}-based \gls{IPS} that produces reliable cm accuracy is yet to be found. Our RadarLRP, an \gls{IPS} for AMRs, attempts to close this gap.
The basic idea and a few initial studies for some system components are reported in \cite{ipin_pascal, ipin_sven, irs25}.
This paper describes the RadarLRP system and its experimental evaluation.
Part~II \cite{radarlrp_part2} addresses reflector placement.
RadarLRP uses a low-cost, single-channel, mm-wave \gls{CS} radar \cite{infineon2023bgt60tr13c_datasheet} as the active localization sensor.
The \gls{CS} radar is installed on the \gls{AMR} and oriented towards the ceiling. It detects locally observable, passive radar retro-reflectors in its sensing range. The retro-reflectors are installed at known positions on the ceiling and serve as position references. We refer to these position references as \glspl{LRP} \cite{ipin_pascal}. By combining large bandwidth with simple radar and reflector hardware, RadarLRP achieves 2D cm positioning accuracy while maintaining low system cost and power consumption. 

\textbf{Contributions:} This article builds on our previous works on the RadarLRP system \cite{ipin_pascal,ipin_sven,irs25}.
Previously, radar perception and localization were only tested in a simplified raytracing simulation with a short trajectory in a small room \cite{ipin_pascal}, and the LRP placement optimization and its effect on localization were evaluated using the theoretical model (Sec.~\ref{sec:overview_model}) \cite{ipin_sven}.
In this article, we integrate our individual works on demonstrator design, a raytracing simulator, radar signal processing for LRP detection, and AMR localization into a complete RadarLRP system and build a demonstrator.
We evaluate it with raytracing-simulated and real baseband signals.
The LRP placement is optimized with the algorithm of the companion paper Part~II \cite{radarlrp_part2}.

Our contributions are:

\begin{itemize}
	\item 
	LRP detection: We use a standard \gls{OS-CFAR}-based detection chain that extracts LRP ranges and relative velocities from \gls{rD} maps in cluttered indoor environments.

	\item 
	Localization algorithm: We extend our particle filter for \gls{AMR} localization \cite{ipin_pascal, ipin_sven} by adding \gls{KLD} sampling, gating, and \gls{NN} LRP assignments.
	We also adapt the particle weight computation.
	
	\item 
	Raytracing simulation improvements: 
	We calibrate our raytracing-based hybrid baseband RadarLRP simulator \cite{irs25} with real data from some demonstrator experiments, so that the simulated baseband signals better reflect the real ones.
	
	\item 
	Simulation study:
	With raytracing-simulated baseband signals and exact ground truth, we investigate how the number of LRPs, clutter, and interactions between LRPs in the \gls{rD} map, i.e., mutual distortions of their peaks, affect the localization in a larger room.

	\item Real-world demonstration: We build and test a RadarLRP demonstrator in the laboratory.
	We report the 2D localization errors with real data for different bandwidths and reflector sizes.
\end{itemize}

The code of the RadarLRP framework and the data of this article, i.e., the demonstrator recordings, the simulated baseband signals, and the localization results, are publicly available.\footnote{Code: \url{https://github.com/SvenHinderer/RadarLRP}. Data: \url{https://doi.org/10.5281/zenodo.25629710}.}

The remainder of this article is organized as follows.
Section~\ref{sec:overview} gives an overview of the RadarLRP system and its three representations.
Section~\ref{sec:rel_works} reviews related work on radar-based indoor positioning with active and passive position references.
Section~\ref{sec:model} formalizes the theoretical RadarLRP model and summarizes the LRP placement optimization of Part~II \cite{radarlrp_part2}.
Section~\ref{sec:detection} describes the LRP detection chain, and Sec.~\ref{sec:particlefilter} the \acrlong{MCL}-based AMR localization.
Section~\ref{sec:raytracing_tuning} calibrates the raytracing simulator with real data.
Section~\ref{sec:exp} evaluates RadarLRP in simulation and with the demonstrator.
Section~\ref{sec:discussion} discusses open directions, and Sec.~\ref{sec:con} concludes the article.

\section{RadarLRP System Overview}
\label{sec:overview}
RadarLRP localizes the AMR from the radar reflections of LRPs at known positions.
Each LRP gives a (range, relative velocity) feature extracted from a measured \gls{rD} map. The passive LRPs are not identifiable. Therefore, we face a feature-based, global localization problem with unknown correspondences between features and LRPs \cite{prob_robotics, irs25}. The unknown LRP IDs cause ambiguities in positioning with RadarLRP.
We reduce them by optimizing the LRP placement during system design and by using \gls{MCL}.
\gls{MCL} \cite{prob_robotics} is a particle filter-based localization method capable of iteratively resolving positioning ambiguities.
RadarLRP may integrate additional angular or polarimetric information of LRPs to further resolve ambiguities, but we omit such extensions in this paper, as they increase the radar system complexity.

\begin{figure*}[t]
	\centering
	
	\begin{minipage}[b]{0.48\textwidth}
		\centering
		\subfloat[Theoretical model \cite{ipin_sven}.]{%
			\label{fig:abstract_model}
			\includegraphics[width=0.6\textwidth]{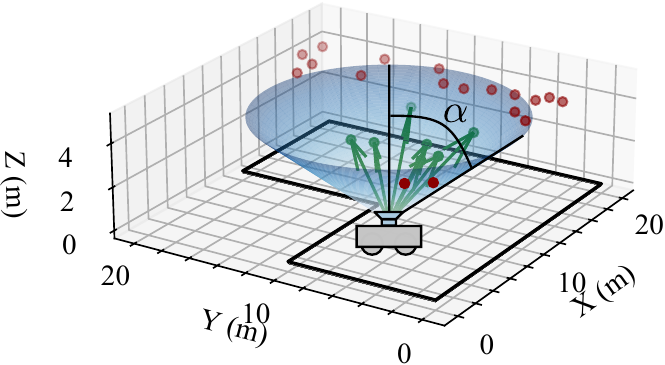}%
		}
		
		\vspace{0.3em}
		
		\subfloat[Raytracing simulator \cite{irs25}.]{%
			\label{fig:raytracer}
			\includegraphics[width=0.6\textwidth]{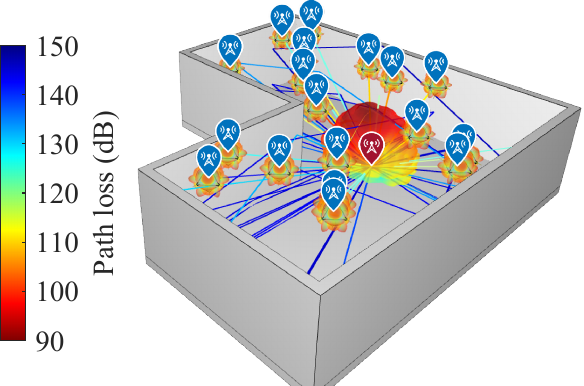}%
		}
	\end{minipage}
	\hfill
	\begin{minipage}[b]{0.48\textwidth}
		\centering
		\subfloat[Demonstrator.]{%
			\label{fig:demo}
			\includegraphics[height=6.3cm]{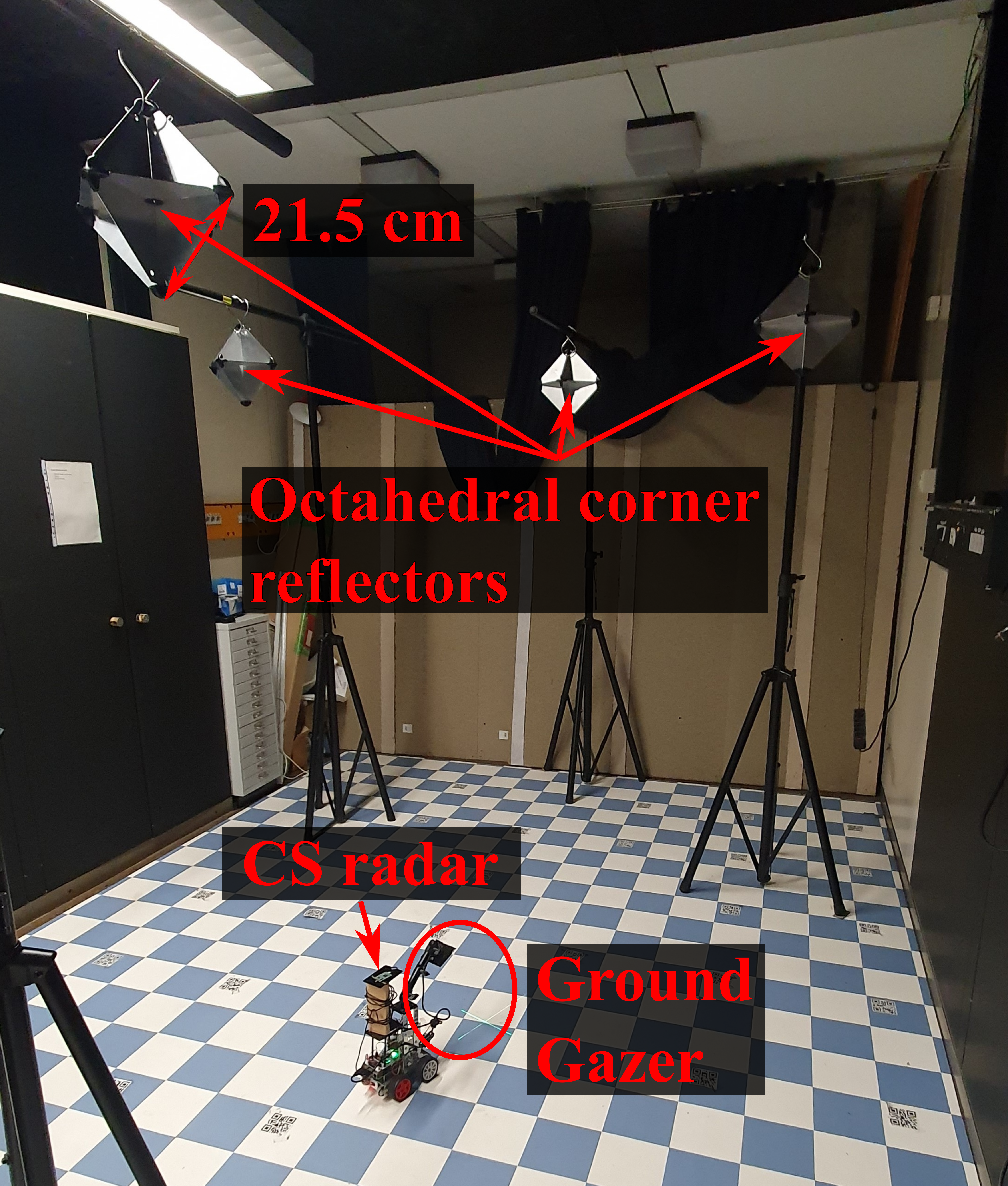}%
		}
	\end{minipage}
	
	\caption{Three different representations of RadarLRP. 
		(a) The theoretical model \cite{ipin_sven} used for LRP placement optimization and as the measurement model for localization. 
		(b) The raytracing simulator \cite{irs25} employed for generating synthetic radar signals and extended RadarLRP evaluation.
		(c) The RadarLRP demonstrator with real radar hardware, LRPs of side length \SI{21.5}{cm}, and the GroundGazer position reference system \cite{GG}.}
	\label{fig:overview}
\end{figure*}

Like other RF-based systems, RadarLRP suffers from multi-path components indoors.
We mitigate the effects of the resulting spurious detections not at the detection level, but rather at the localization level through gating in MCL.
In addition, an LRP reflects the electromagnetic wave predominantly back in the direction of its arrival.
A multi-path component of an LRP therefore typically follows the same indirect path in both directions and is attenuated by at least two reflections in the environment, whereas one reflection suffices for an active beacon.
This can reduce the distortion of the direct LRP peak.

The radar has a high, yet limited ability to resolve reflections by individual LRPs and by the environment (clutter). As we will show in the results, this limits RadarLRP's accuracy. The LRPs' resolvability depends not only on the radar bandwidth and corresponding range resolution, but also on the spatial \gls{LRP} placement, which motivates the optimization of LRP placement in Part~II \cite{radarlrp_part2}.
How strongly unresolved LRPs affect the positioning also depends on our MCL, which allows many-to-one assignments for merged detections.

We employ a planar LRP placement with a fixed and known LRP height $\zLRP$ for all LRPs. This simplifies the LRP installation and avoids mutual LRP shadowing.
An extension to 3D LRP placement is possible, but out of the scope of this work. As we perform planar \gls{AMR} localization, the radar height $\zAMR=\SI{33.6}{cm}$ on the AMR is also fixed and known. Fig.~\ref{fig:overview} illustrates the RadarLRP system in three representations.

\subsection{Theoretical Model}
\label{sec:overview_model}
Fig.~\ref{fig:abstract_model} depicts the theoretical RadarLRP model. An active CS radar on the \gls{AMR} (at the cone vertex) senses \glspl{LRP} above it.
Detected LRPs are shown as green dots, while undetected LRPs are in red.
This theoretical model omits radar signal processing, including \glspl{FA} and missed detections, and provides the true LRP ranges and relative velocities for a given LRP placement and AMR position and speed.

We apply this theoretical model for the offline LRP placement optimization and in the measurement model for \gls{AMR} localization.
The high abstraction level yields fast computations.
However, the model does not allow for a realistic evaluation of the system.

\subsection{Raytracing Simulator}
Experiments with the demonstrator are time-consuming and limited to our small laboratory.
The position labels are also subject to measurement error.
The raytracing simulator enables controlled localization experiments with exact AMR position and velocity ground truth, including larger rooms, different numbers of LRPs, and scenarios with and without clutter.
Fig.~\ref{fig:raytracer} shows our hybrid baseband channel simulator from \cite{irs25} that approximates the electromagnetic wave propagation using discretized rays.
Rays emitted by the radar that bounce off the reflector centers are computed with the radar equation using simulated octahedral \gls{RCS} patterns and a measured antenna gain pattern \cite{irs25}.
They are fused with rays from room reflections computed by MATLAB raytracing \cite{matlabraytracer}.
The raytracing simulator outputs raw radar baseband signals.
We calibrate some of its parameters with real data from the demonstrator (Sec.~\ref{sec:raytracing_tuning}).

\subsection{Demonstrator}
The image in Fig.~\ref{fig:demo} shows our RadarLRP demonstrator in the laboratory. Above the radar, we installed multiple octahedral corner reflectors \cite{octahedral} as LRPs. We chose octahedral corner reflectors as they require no maintenance, have a large \gls{RCS} over a wide angular range and point target-like behavior in the far field, and are inexpensive, commercially available, and easy to manufacture.
Alternative, more compact retro-reflectors like 3D-printed Luneburg lenses \cite{3D_luneburg} and Van Atta arrays \cite{van_atta_inkjet, van_atta_60GHz, millimetro, van_atta_mimo_newer} may serve as LRPs.

We perform real-world experiments with the demonstrator and report the error statistics w.r.t. the bandwidths $B\in\left\{\SI{1}{GHz},\SI{2}{GHz},\SI{4}{GHz}\right\}$ and two different reflector sizes.
Our self-developed \gls{GG} optical reference system for localization \cite{GG} gives more precise, absolute AMR position labels as reference for the evaluation. We use \gls{GG} as we have no access to a metrology-grade reference system.

For our demonstrator in the laboratory of size $\sim\SI{12}{m^2}$, the total cost is around $\$400$, mainly for the Infineon BGT60TR13C CS radar development kit \cite{infineon2023bgt60tr13c_datasheet} and 4 LRPs.
A cost-optimized system without the evaluation board and with custom LRPs would cost considerably less.
Our \gls{GG} reference system requires only a low-cost webcam and a chessboard floor and costs around $\$250$ for the laboratory.
\gls{GG} costs less than RadarLRP in our laboratory.
We discuss how the infrastructure cost of RadarLRP scales with the room area in Sec.~\ref{sec:discussion}.

\section{Related Work}
\label{sec:rel_works}

\subsection{FMCW Radar-Based Indoor Positioning}
\gls{FMCW} mm-wave radar is applied for indoor tracking of persons \cite{radar_indoor_person, indoor_people_tracking_iss} or drones \cite{fmcw_drone_tracking_indoor}. These applications do not place the radar(s) on the \gls{AMR}, but on walls or on the ceiling. Various works use them for mapping \cite{mapping_millimap, fmcw_indoor_sar_2018, SAR_indoor_mapping_60GHz_FMCW}, \gls{SLAM} \cite{radar_slam_jade,Indoor_Radar_SLAM_2013}, or radar odometry \cite{cfear_radar_odo,millirio_odometry}. These approaches only give relative position information in unknown environments and are generally more complex and less accurate, whereas we target absolute positioning.

By measuring the distance and angle between a primary and a secondary radar, a \SI{24}{GHz} \gls{FMCW} system reports absolute cm to dm accuracy \cite{24_GHz_secondaryradar}. While only one active radar is required as a position reference, the strict \gls{LOS} requirement limits the suitability for \gls{AMR} navigation. The system in \cite{indoor_radar_multi_aoa} localizes with \gls{AOA} measurements between a primary and multiple secondary radars at known positions. Errors around \SI{20}{cm} are reported with three reference radars and \gls{LOS} conditions.

Systems based on cameras \cite{cv_loc_survey} or \gls{LiDAR} \cite{lidar_mm_reflector} also use passive position references.
Flat metal ceiling mirrors have also been used for \gls{NLOS} communication at \SI{60}{GHz} \cite{NLOS_comm_ceiling_mirrors}.
For radar, \glspl{IPS} with fully passive position references are rare \cite{passive_uwb_backscatter}, \cite{li2026_range_only}.
Related works primarily investigate semi\nobreakdash-passive backscatter tags \cite{rf_tag_phase,backscatter_2013,hawkeye,van_atta_mimo_newer,van_atta_mimo_2,van_atta_sar,dopplertag1, mm_siemens,minav_drones,dopplertag2,60GHz_backscatter} for positioning.

\subsection{Radar-Based Backscatter Systems for Indoor Positioning}
Most semi-passive backscatter systems estimate the tag position with one or more radars at fixed and known positions.
Conversely, some systems have fixed and known tag positions and estimate the position of a radar \cite{dopplertag2, van_atta_mimo_newer,minav_drones}.
Most employ \gls{FMCW} radars and estimate the tag range in the frequency domain, while phase-based ranging is also possible \cite{rf_tag_phase,dopplertag1}.
Backscatter tags enable low-power AMR self-localization.
Retro-reflecting Van Atta arrays provide large tag detection ranges \cite{hawkeye, van_atta_mimo_newer, millimetro, van_atta_inkjet}, with high \gls{RCS} over a wide angular range and cross-polarized reflection.
As clutter is primarily co-polarized, this can improve tag-clutter separation \cite{van_atta_mimo_newer}.
Van Atta arrays are also explored for \gls{NLOS} localization \cite{van_atta_nlos_subcm, van_atta_nlos}. 

Modulating the backscattered signals makes tags identifiable and separates the tags from static clutter, enabling precise tag ranging. Reported accuracies range from sub-mm to mm for tag localization \cite{mm_siemens, hawkeye, van_atta_sar, dopplertag1, rf_tag_phase} and from cm to dm for radar localization on a static forklift \cite{van_atta_mimo_newer} or a mobile drone \cite{minav_drones}. Another active backscatter system uses rotating landmarks \cite{rotating_landmark}, such as fans, and their micro-Doppler signature for detection.

RadarLRP is similar to semi-passive reflector systems in exploiting reflector-clutter separation, but the mechanisms differ. RadarLRP employs simpler, fully passive reflectors and achieves separation through high bandwidth and relative LRP velocity information in addition to clutter-degraded LRP range. The LRP-specific Doppler frequency shift thus replaces active tag modulation. RadarLRP moves complexity from the reflector hardware to algorithms, particularly to offline LRP placement optimization and \gls{MCL}.

Two systems with fully passive reflectors are closest to our approach \cite{passive_uwb_backscatter, li2026_range_only}.
The system in \cite{passive_uwb_backscatter} uses corner reflectors on the floor to localize a headset-mounted UWB radar. It uses three reflectors, similar to the four LRPs of our initial RadarLRP study \cite{ipin_pascal}. A neural network estimates the three reflector ranges from a time series of range profiles without identifying the reflectors. The system then solves $3!$ trilateration problems for all reflector-ID permutations, using penalty terms to enforce feasible positions and trajectories, and selects the best solution. It achieves an average 2D positioning error of around \SI{20}{cm} with range bins of \SI{5}{cm}.
The positioning errors remain stable for reflector ranges up to about \SI{5}{m}, but increase more sharply beyond that and in the presence of clutter.
It is also limited to small areas with \gls{LOS} to all reflectors and requires substantial efforts for data collection and neural network training prior to deployment.

The system in \cite{li2026_range_only} localizes a \SI{77}{GHz} \gls{FMCW} radar in 3D using a single transmit-receive channel, one chirp per frame, and three passive corner reflectors near the floor.
Starting from an established assignment, it tracks the three reflector peaks in the range profile by their range continuity and trilaterates the radar position in each valid frame without relative velocity or a motion model.
With \SI{3.8}{GHz} bandwidth, the \gls{RMSE} is around \SI{1}{cm} on a linear stage \SI{3}{m} from the reflectors and \SI{3.9}{cm} relative to a taped reference path for a manually pushed cart.
All three reflectors must be visible and separable in range, and the work analyzes the reflector placement for range separability.

Passive reflectors are generally avoided as position references because they are difficult to identify and separate from clutter.
Both systems above rely on three simultaneously visible reflectors.
To our knowledge, apart from \cite{li2026_range_only} and our preliminary works \cite{ipin_pascal, ipin_sven, irs25}, the combination of a single-channel \gls{FMCW} radar and fully passive, unidentifiable reflectors has not been investigated for AMR navigation.
RadarLRP addresses global localization in larger areas, where the number and the set of visible LRPs change as the AMR moves.
We use the relative velocity from a chirp sequence for LRP detection and gating, and combine the detections with odometry in \gls{MCL} to resolve the global ambiguity over time without a known initial position or LRP assignment.
We demonstrate with real radar data in our laboratory that RadarLRP achieves median 2D positioning errors below the range resolution after the \gls{MCL} has resolved this ambiguity.

The placement of position references strongly affects the performance of reference-based \glspl{IPS}, and it is often optimized with heuristic or metaheuristic algorithms \cite{iterative_placement_gdop, popt_nsga2, wiwi_ap_pso}.
We review this field and present our LRP placement optimization in Part~II \cite{radarlrp_part2}.

\section{Theoretical Model}
\label{sec:model}
We formalize the theoretical model in Fig.~\ref{fig:abstract_model} as follows.
The room is a 2D area $\Omega_{\mathrm{room}}\subset\mathbb{R}^2$ with a polygon boundary.
The $j$-th of $R$ LRPs has the 3D position $\underline{q}_j=[x_j, y_j, \zLRP]^T\in\mathbb{R}^3$, $1\leq j\leq R$, where $\underline{x}^T$ denotes the transpose of a column vector $\underline{x}$ and the LRP height $\zLRP$ is fixed.
The set of positions of all LRPs is $\mathcal{R}=\{\underline{q}_j, 1\leq j\leq R \}$.
The radar is mounted on the AMR at the fixed height $\zAMR$, and we use the radar position $\underline{p}=[x, y, \zAMR]^T\in\mathbb{R}^3$ as the AMR position.

From an AMR position $\underline{p}$, only a subset of all LRPs is visible, whose indices form the set $\mathcal{J}(\underline{p})\subseteq\{1,\,\dots,R\}$.
A visible LRP has to lie inside the cone above the radar in Fig.~\ref{fig:abstract_model}.
The cone represents the angle-dependent antenna gain of the single-channel radar and the angle-dependent \gls{RCS} of the reflectors, and it thereby limits the LRP detection range.
For a planar LRP placement, an LRP lies inside the cone if its horizontal distance to the AMR is at most $r_{\mathrm{disk}}=(\zLRP-\zAMR)\tan(\alpha)$, where $\alpha$ is the angle between the vertical cone axis and the cone surface.
In addition, the LRP must have \gls{LOS} to the radar, which we test by raycasting \cite{ipin_sven}.
In this study, we assume an empty room, i.e., only the walls can block the \gls{LOS}.
Objects in the room, e.g., machines or racks, depend on the specific environment and are not modeled.
They may occlude LRPs and cause missed LRPs.
The \gls{MCL} can handle missed LRPs (Sec.~\ref{sec:mcl_weight}), but the LRP placement then no longer guarantees four visible LRPs.

The AMR at position $\underline{p}$ moves with the velocity vector $\underline{v}=[v_{x}, v_{y}, 0]^T\in\mathbb{R}^3$.
For each visible LRP $j\in\mathcal{J}(\underline{p})$, the feature vector $\underline{m}^j=[r^j, v^j]^T\in\mathbb{R}^2$ holds the range
\begin{equation}
	\label{eq:LRPrange}
	r^j=\|\underline{p}-\underline{q}_j\|
\end{equation}
and the relative radial velocity
\begin{equation}
	\label{eq:LRPvelocity}
	v^j= \underline{v}^T\frac{\underline{p}-\underline{q}_j}{\|\underline{p}-\underline{q}_j\|},
\end{equation}
i.e., the projection of the AMR velocity vector $\underline{v}$ onto the direction of the ray pointing from $\underline{q}_j$ to $\underline{p}$.
It is negative when the AMR approaches the LRP.
The ideal LRP feature set of AMR position $\underline{p}$ is $\mathcal{Z}(\underline{p}) =\left\{\underline{m}^{j},j\in\mathcal{J}(\underline{p}) \right\}$.
This theoretical model serves as the measurement model in the localization in Sec.~\ref{sec:particlefilter}.

The LRP placement affects both the positioning ambiguity and the positioning accuracy.
In Part~II \cite{radarlrp_part2}, we optimize the LRP placement for a given room with a multi-objective \gls{PSO} algorithm.
It minimizes two conflicting objectives, which are evaluated on a grid of AMR positions in the room.
The first objective $f_1$ quantifies the global ambiguity between the LRP range fingerprints of different AMR positions, which is caused by the unidentifiable LRPs.
For an efficient calculation, we design a binary vector as the fingerprint of an AMR position, which marks the range bins containing LRPs.
The second objective $f_2$ is the mean \gls{HDOP} in the room, which describes the local positioning accuracy once ambiguities are resolved.
Lower values are better for both objectives.
The constraints are at least four visible LRPs at every evaluated AMR position and a minimum distance of \SI{0.5}{m} between LRPs and between LRPs and walls.
All LRP placements in this article are optimized with this algorithm.
This is a challenging constrained multi-objective optimization problem, for which we propose a dedicated \gls{PSO} algorithm in Part~II \cite{radarlrp_part2}.

\section{Range-Doppler Map and LRP Detection Chain}
\label{sec:detection}
\begin{figure*}[t]
	\centering
	
	\subfloat[Real rD map.]{%
		\includegraphics[width=0.31\textwidth]{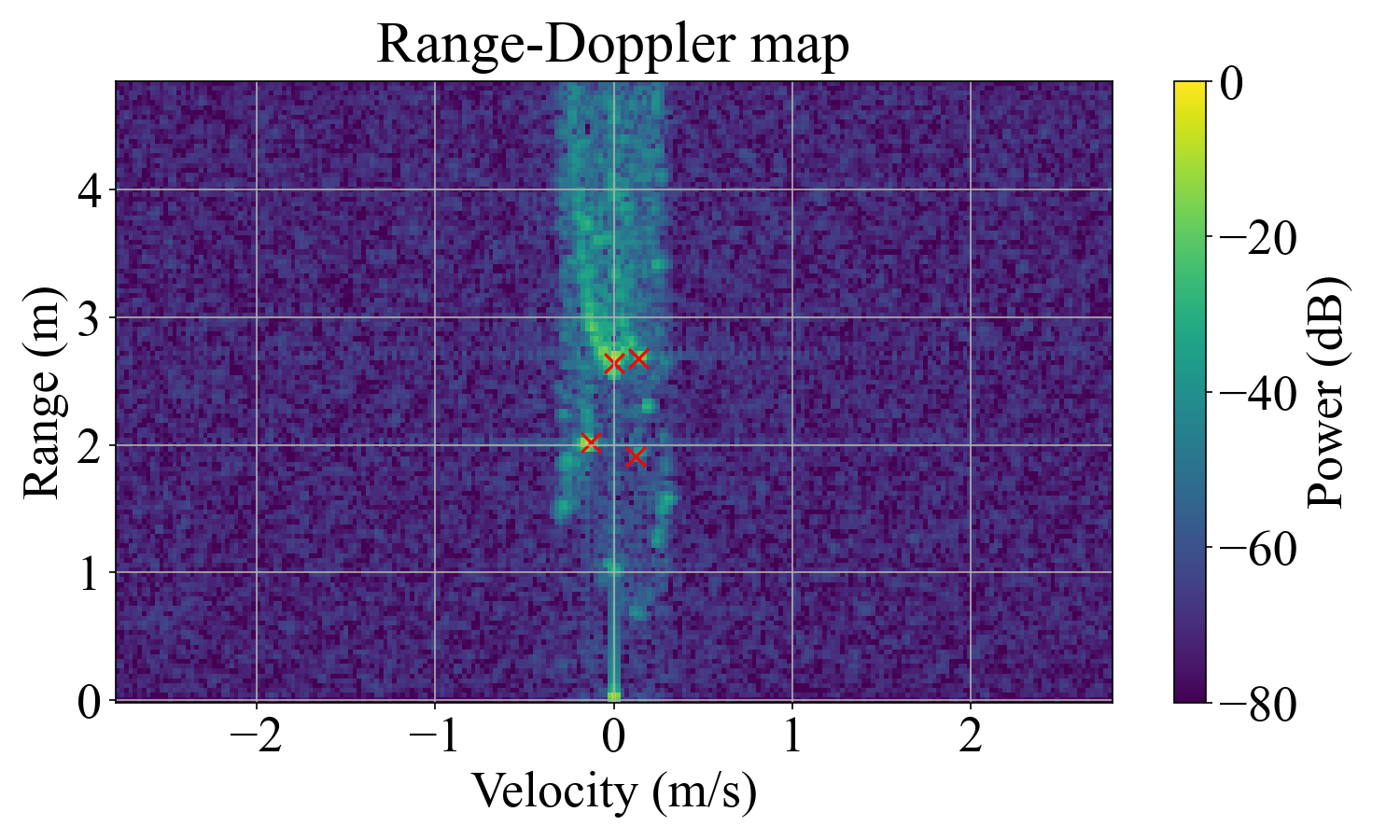}
		\label{fig:rD_real}%
	}\hspace{0.02\textwidth}%
	\subfloat[Real detections.]{%
		\includegraphics[width=0.31\textwidth]{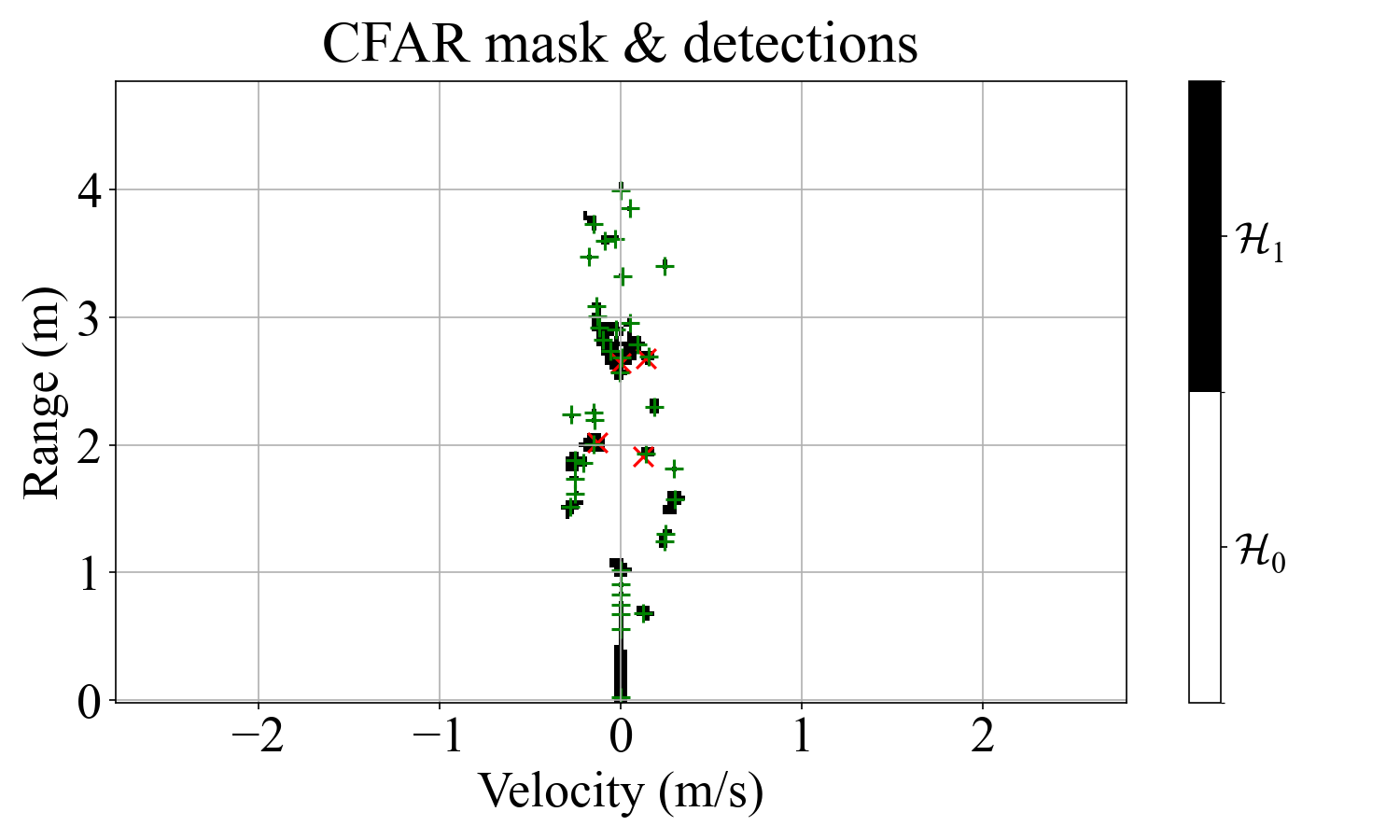}%
		\label{fig:cfar_real}
	}\hspace{0.02\textwidth}%
	\subfloat[Real localization.]{%
		\includegraphics[width=0.31\textwidth]{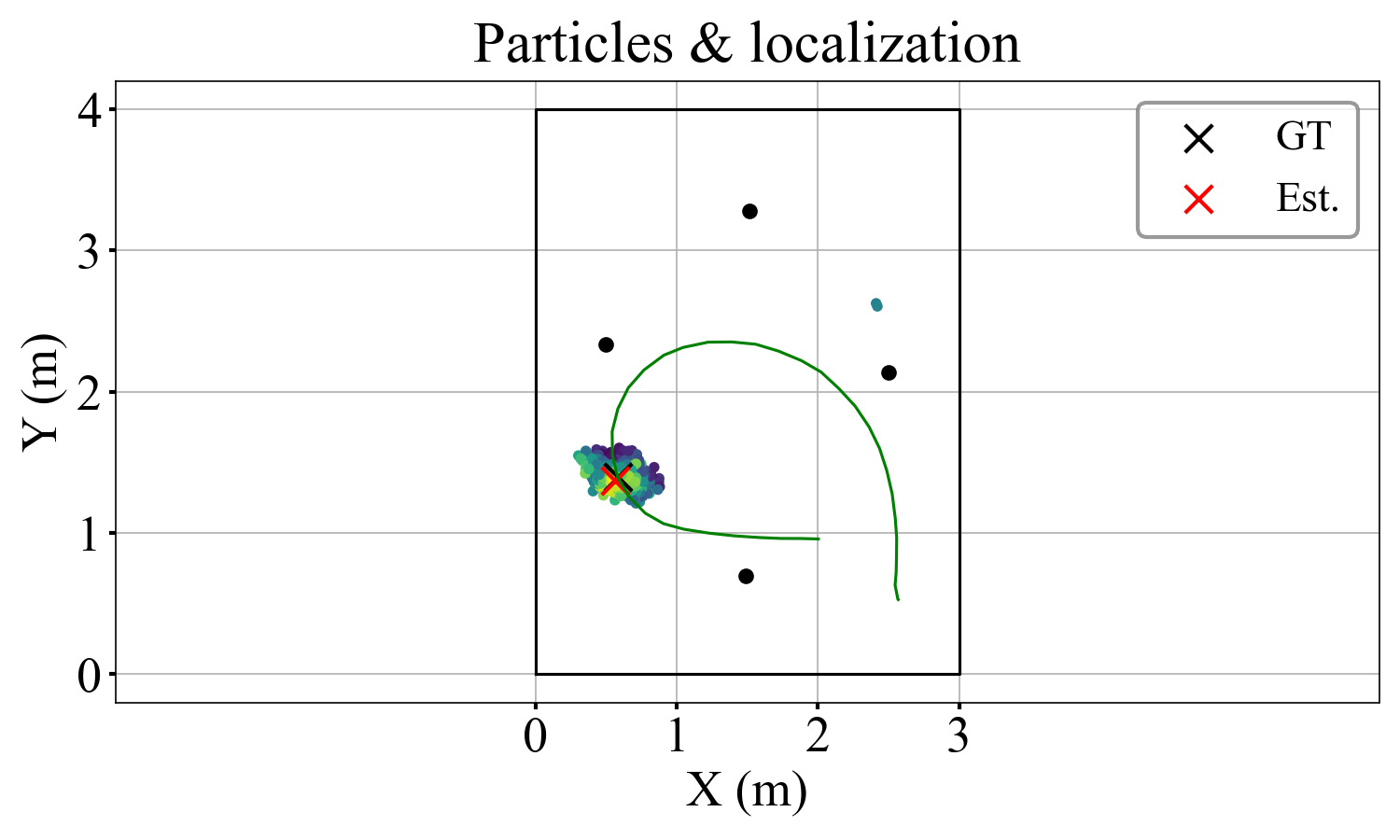}
		\label{fig:mcl_real}
	}\\
	
	\subfloat[Simulated rD map.]{%
		\includegraphics[width=0.31\textwidth]{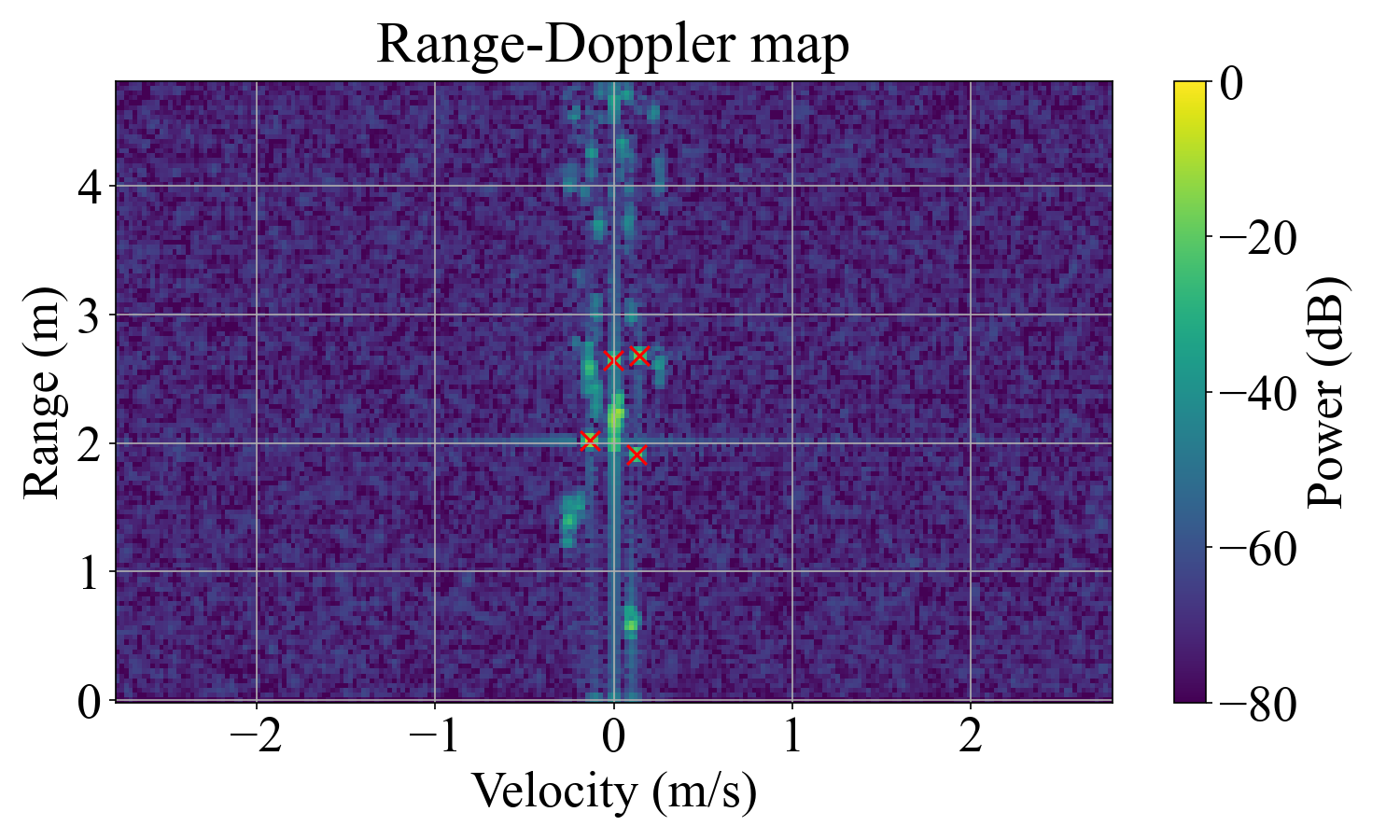}%
		\label{fig:rD_sim}
	}\hspace{0.02\textwidth}%
	\subfloat[Simulated detections.]{%
		\includegraphics[width=0.31\textwidth]{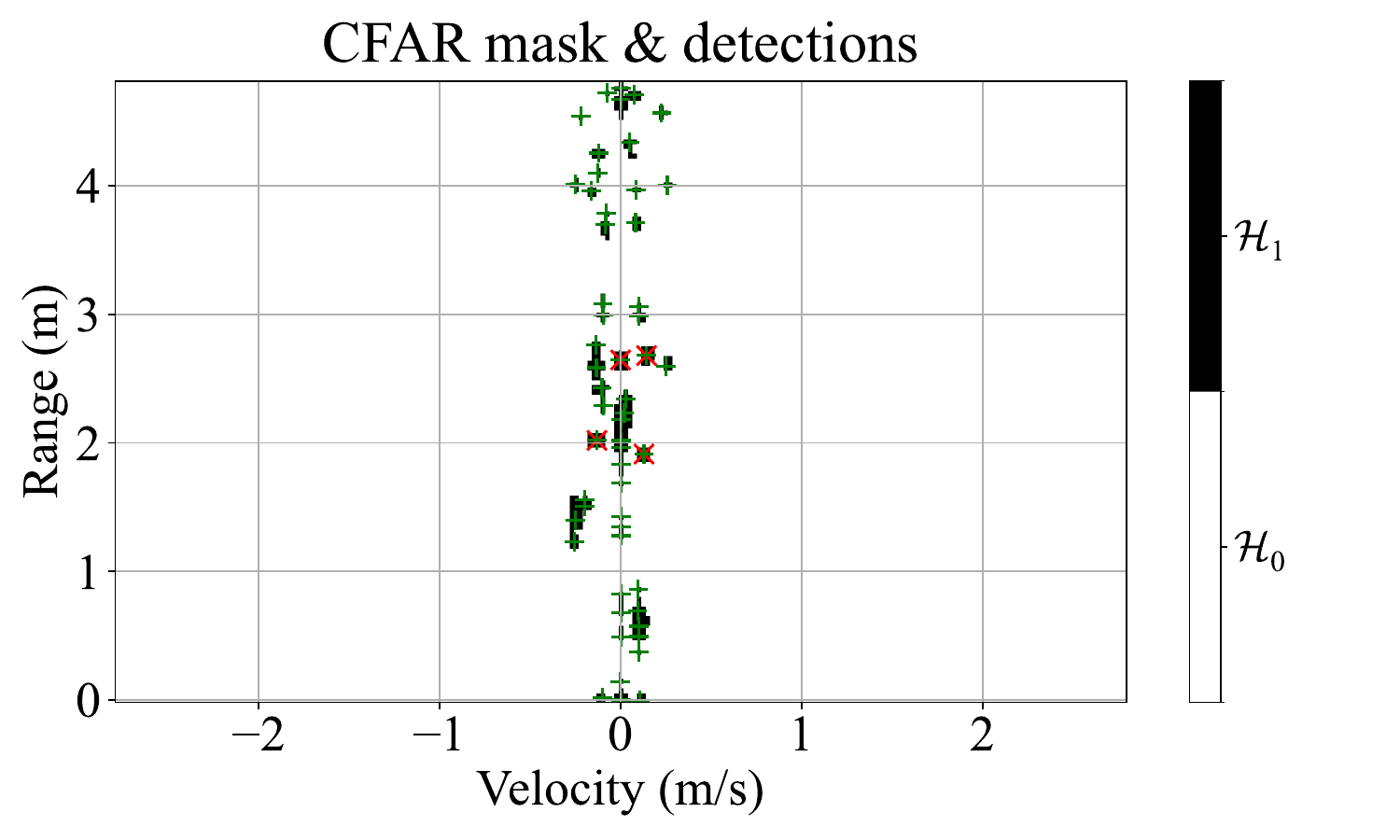}
		\label{fig:cfar_sim}%
	}\hspace{0.02\textwidth}%
	\subfloat[Simulated localization.]{%
		\includegraphics[width=0.31\textwidth]{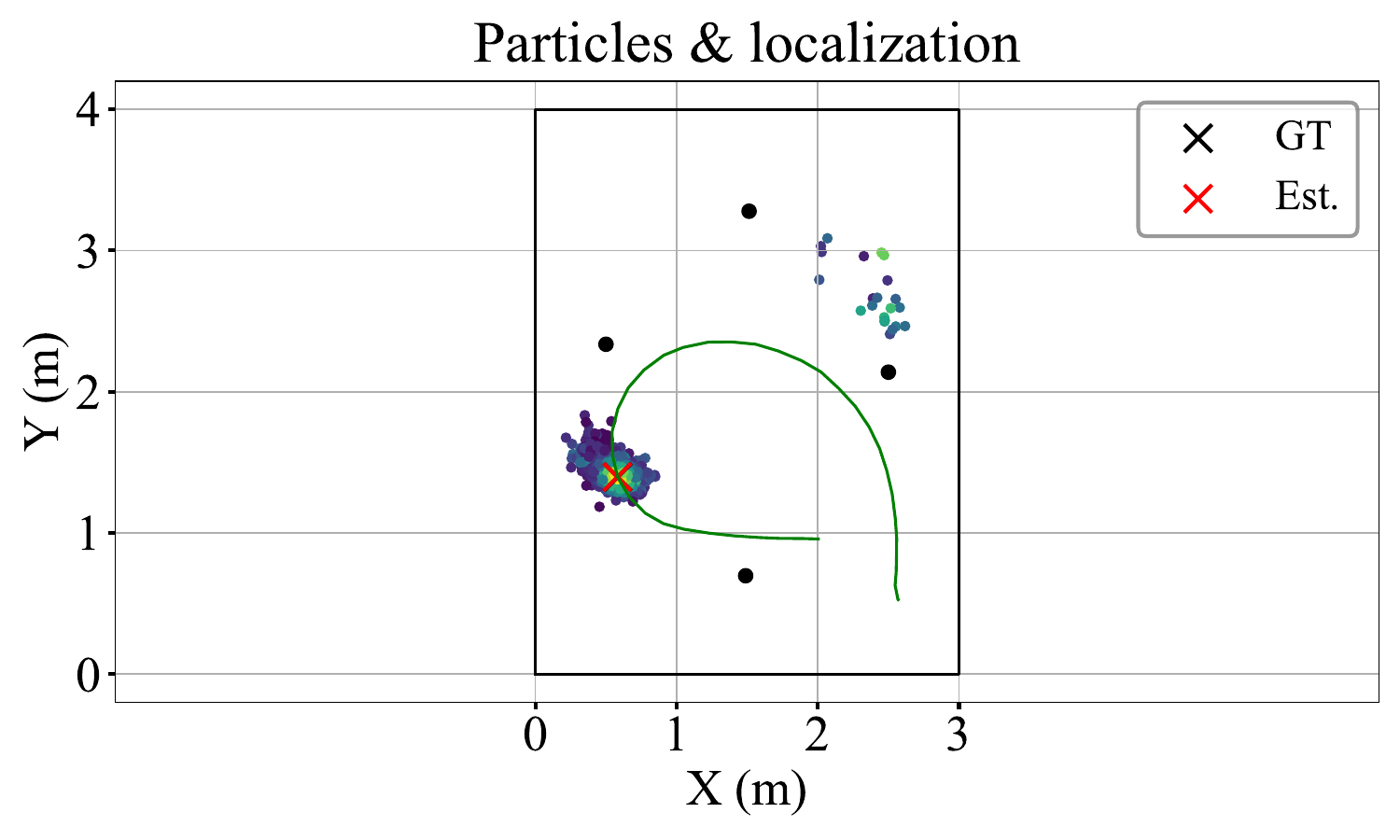}
		\label{fig:mcl_sim}
	}
	
	\caption{Real and simulated rD maps in (a), (d), OS-CFAR masks (black) and detections (green crosses) in (b), (e), and the MCL in (c), (f). The top row depicts the real demonstrator data and the bottom row is a reproduction with raytracing-simulated baseband signals. The snapshot is taken at $t=27$ and with $B=\SI{4}{GHz}$. In both cases, the MCL has almost resolved the initial, global ambiguity. The red crosses in (a), (b), (d), (e) are the LRP ground truth. In the top row, it is computed from GG's position labels. There, the LRP Doppler is computed from LRP range differences between time steps and is less accurate.}
	\label{fig:ray_tuning}
\end{figure*}

The LRP detection chain transforms a real or raytracing-simulated 2D radar baseband frame $\mathbf{Y}^t$ in the time domain at time index $t$ into a set of feature vectors $\underline{m}_k^t\in\mathcal{Z}_{\mathrm{rD}}^t$, where $k$ indexes the detections.
The baseband frame $\mathbf{Y}^t$ holds the sampled baseband signals of all chirps of one \gls{CPI}, i.e., fast-time samples per chirp over slow time.
From $\mathbf{Y}^t$, we compute the \gls{rD} map $\mathbf{X}^t=\left|\operatorname{FFT2D}(\mathbf{Y}^t)\right|^2$ by 2D \gls{FFT} \cite{irs25}, and $\mathcal{Z}_{\mathrm{rD}}^t$ contains the estimated range and relative velocity of the targets detected in $\mathbf{X}^t$.
Fig.~\ref{fig:rD_real} gives a real rD map example.
LRP detection is a pre-processing step for the particle filter in Sec.~\ref{sec:particlefilter}, which takes $\mathcal{Z}_{\mathrm{rD}}^t$ plus AMR odometry as inputs and returns the \gls{AMR} position.

The rD map $\mathbf{X}^t\in\mathbb{R}^{N_r\times N_D}$ has $N_r$ range bins and $N_D$ relative velocity (Doppler) bins.
The rD bins hold the squared magnitudes of the corresponding complex-valued rD spectrum.
For a detailed description of the radar sensor, our rD processing, and \gls{CS} radar, we refer to \cite{infineon2023bgt60tr13c_datasheet}, \cite{irs25}, \cite{principles_modern_radar}, respectively.
The parametrization of the transmitted \gls{CS} waveform determines the range resolution $\Delta r$, velocity resolution $\Delta v$, maximum range $r_{\mathrm{max}}$, and maximum velocity $v_{\mathrm{max}}$.

Simultaneous high LRP recall and low \gls{FA} rate are not possible indoors with a single-channel radar and passive reflectors of restricted size.
Since we can later handle a high \gls{FA} rate with probabilistic tracking and outlier filtering, the detection chain is designed and optimized for a high LRP recall.

\begin{figure}
	\centering
	\includegraphics[width=0.7\linewidth]{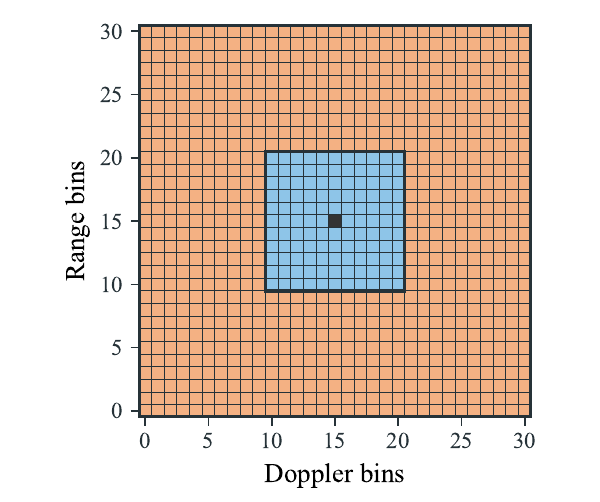}
	\caption{\gls{CFAR} window: Reference cells (orange) and guard cells (blue) around the \gls{CUT} (black).}
	\label{fig:cfarwindow}
\end{figure}

An \gls{OS-CFAR} detector \cite{richards_modern_radar} estimates a binary target mask from the rD map that discriminates rD bins into target-plus-interference $\mathcal{H}_1$ and only interference $\mathcal{H}_0$, as depicted in Fig.~\ref{fig:cfar_real}.
\gls{OS-CFAR} is relatively robust w.r.t. the power of other LRPs or clutter in the reference cells used for the detection threshold computation.
This allows reliable LRP detection indoors.
Our detector employs a square-shaped guard-cell band of width 5 cells around the \gls{CUT} and a square-shaped reference-cell band of width 10 cells around the guard cells, as depicted in Fig.~\ref{fig:cfarwindow}.

The threshold is computed from the 672nd of the 840 ordered reference cells, and the nominal \gls{FA} rate is set to $P_{\mathrm{FA}}=10^{-8}$.
The nominal $P_{\mathrm{FA}}$ assumes homogeneous interference, while the indoor interference is dominated by clutter.
With the selected rank of the order statistic used for the threshold, the detector achieves high LRP recall but also detects many isolated indoor clutter peaks above the surrounding interference level.
The low nominal $P_{\mathrm{FA}}$ limits the number of these clutter detections.

Point target-like LRPs produce sharp peaks in the rD map.
We retain a detected rD bin only if its value is maximal among the detected bins in its $3\times3$ neighborhood.
Each preserved rD bin produces a detected target, where the range and velocity are estimated with a weighted mean using the same $3\times 3$ window and the squared rD bin magnitudes as weights.
We chose a simple weighted mean with a small window as it is fast and robust w.r.t. LRP peak distortions by other LRPs or clutter.
The relative velocity $v$ of a target also changes the beat frequency within each chirp \cite{irs25}, which shifts its range peak by $\frac{f_c T_c}{B}v$, where $f_c$ is the carrier frequency, $T_c$ the chirp duration, and $B$ the bandwidth.
We remove this range-Doppler coupling from each estimated range with the estimated relative velocity of the same detection.
The unpruned \gls{OS-CFAR} mask (black $\mathcal{H}_1$ bins) overlaid with the final detections (green crosses) is shown in Fig.~\ref{fig:cfar_real}.

\section{Monte Carlo Localization}
\label{sec:particlefilter}
Because the passive LRPs have no unique IDs, positioning is ambiguous even for an optimized LRP placement \cite{radarlrp_part2}.
The AMR pose $\underline{x}^t=[x^t,y^t,\theta^t]^T$ at time step $t$ contains the planar $(x,y)$-coordinates and the heading $\theta$ of the AMR.
The AMR height $\zAMR$ is known and fixed and is therefore not part of the pose.
The pose cannot be estimated uniquely and precisely from the ranges and velocities of the LRPs detected in a single rD map (Sec.~\ref{sec:detection}), and the likelihood function in localization with RadarLRP is multi-modal.
We therefore employ \gls{MCL} to resolve the global ambiguity over time and to smooth the local estimation uncertainty.
\gls{MCL} is a popular solution for such problems due to its modeling power and ease of implementation \cite{prob_robotics}.

MCL is a nonlinear, particle-based Bayes' filter for localization.
For detailed reviews of particle filters, see \cite{pfilter_tutorial, pfilter_remotesensing_review}.
We use the \gls{KLD}-sampling version \cite{kld_sampling,prob_robotics} that adaptively draws new particles until a statistical bound on the \gls{KLD} between the particle-based posterior approximation and the true (AMR) posterior is reached.

\gls{MCL} recursively computes the posterior distribution $p(\underline{x}^t|\mathcal{Z}^{1:t})$ of the AMR pose $\underline{x}^t$ at time step $t$ given all measured LRP features $\mathcal{Z}^{1:t}$ up to $t$.
The posterior is approximated with the set of particles $\mathcal{S}^t=\left\{\left(\underline{x}_s^t,w_s^t\right),\, s=1,\,\dots,N_s^t\right\}$, i.e., discrete, weighted samples from the posterior.
The AMR pose samples $\underline{x}_s^t=[x^t_s, y^t_s, \theta^t_s]^T\in\mathbb{R}^3$, $[x^t_s, y^t_s]^T\in \Omega_{\mathrm{room}}$, with corresponding weights $w_s^t\in\mathbb{R}$ approximate the posterior AMR pose distribution as \cite{pfilter_tutorial}
\begin{equation}
	\label{eq:posterior}
	p(\underline{x}^t|\mathcal{Z}^{1:t})\approx\sum_{s=1}^{N_s^t}w^t_s\delta(\underline{x}^t-\underline{x}^t_s).
\end{equation}
The recursive Bayesian estimation of the posterior at $t$ consists of two steps as follows.

First comes the prediction step to create samples from the proposal distribution $\underline{x}^t_s\sim p(\underline{x}^t|\underline{x}_s^{t-1})$.
This step assumes a Markov process of first order, which might not fully hold in reality, e.g., due to unmodeled environment dynamics \cite{prob_robotics}, but makes computations much simpler.
The proposal distribution $p(\underline{x}^t|\underline{x}_s^{t-1})$ is induced by the possibly nonlinear motion model $f(\underline{x}^{t-1},\underline{u}^{t-1}, \underline{\eta}_s^{t-1})$ of the \gls{AMR}, where $\underline{u}^{t-1}$ is a control input vector and $\underline{\eta}_s^{t-1}$ is a realization of an i.i.d. process noise vector sequence with known distribution \cite{pfilter_tutorial}.
We use the AMR odometry as control input and specify $f$ and the \gls{pdf} of the process noise in Sec.~\ref{sec:mcl_propagation}.
The particle pose $\underline{x}^t_s$ is predicted by drawing a process noise vector $\underline{\eta}_s^{t-1}$ from its \gls{pdf} and computing
\begin{equation}
	\label{eq:prediction}
	\underline{x}^t_s=f(\underline{x}_s^{t-1}, \underline{u}^{t-1}, \underline{\eta}_s^{t-1}).
\end{equation}

The second step of the Bayes' filter is the update step, where the current measurement $\mathcal{Z}_{\mathrm{rD}}^t$ is integrated.
MCL uses the importance weights $w_s^t$ to update the prior (proposal) distribution to form the posterior \eqref{eq:posterior}.
The unnormalized weights $\bar{w}^{t}_s$ are proportional to the likelihood $p(\mathcal{Z}_{\mathrm{rD}}^t| \underline{x}_s^t)$
\begin{equation}
	\label{eq:MCL_weights}
	\bar{w}^{t}_s\propto p(\mathcal{Z}_{\mathrm{rD}}^t| \underline{x}_s^t)
\end{equation}
and normalized as $w_s^t =\frac{\bar{w}_s^t}{\sum_{s'=1}^{N_s^t}\bar{w}_{s'}^t}$ such that all particle weights sum to 1.
The likelihood $p(\mathcal{Z}_{\mathrm{rD}}^t| \underline{x}_s^t)$ is induced from the nonlinear measurement function $h$ that models how the measurement $\mathcal{Z}_{\mathrm{rD}}^t$ was formed from the AMR at pose $\underline{x}^t$ with velocity $\underline{v}^t$
\begin{equation}
	\label{eq:meas}
	\mathcal{Z}_{\mathrm{rD}}^t=h(\underline{x}^{t},\underline{v}^t, \underline{n}^{t}).
\end{equation}
$\underline{n}^t$ models sensing uncertainty and is assumed to be an i.i.d. noise sequence with known distribution.
We realize $h$ with the measurement model of Sec.~\ref{sec:model}, as detailed in Sec.~\ref{sec:mcl_meas}.

\subsection{MCL Loop}
\label{sec:kld_loop}
We give a short pseudo-code description of our custom \gls{MCL} adaptation for RadarLRP positioning in Algorithm~\ref{alg:MCL} before describing the processing steps in detail.
\begin{algorithm}
	\caption{KLD-sampling MCL loop}
	\label{alg:MCL}
	\begin{algorithmic}[1]
		\FOR{$t = 1$ \TO $t_{\mathrm{max}}$}
		\STATE $\mathcal{S}^t \gets \emptyset$, $s \gets 1$
		\STATE $\text{stop condition} \gets \FALSE$
		\WHILE{stop condition is $\FALSE$}
		\STATE $\underline{x}_s^{t-1} \gets \text{Draw particle pose from}~ \mathcal{S}^{t-1}$~ Sec.~\ref{sec:kld_loop}
		\STATE $\underline{x}_s^t \gets \text{Predict particle pose}$~ Sec.~\ref{sec:mcl_propagation}
		\STATE $\mathcal{Z}_s^t \gets \text{Predict particle LRP features}$~ Sec.~\ref{sec:mcl_meas}
		\STATE $\mathcal{A}_{s,k}^t \gets \text{Compute feature assignments}$~ Sec.~\ref{sec:gating_assignment}
		\STATE $\bar{w}_s^t \gets \text{Compute particle weight}$~ Sec.~\ref{sec:mcl_weight}
		\STATE $\mathcal{S}^t \gets \mathcal{S}^t \cup \{(\underline{x}_s^t, \bar{w}_s^t)\}$
		\STATE $\text{stop condition} \gets \text{KLD criterion}$~ Sec.~\ref{sec:kld_loop}
		\STATE $s \gets s+1$
		\ENDWHILE
		\FOR{$s = 1$ \TO $N_s^t$}
		\STATE $w_s^t \gets\frac{\bar{w}_s^t}{\sum_{s'=1}^{N_s^t}\bar{w}_{s'}^t}$~ Sec.~\ref{sec:particlefilter}
		\ENDFOR
		\STATE $\hat{\underline{p}}^t \gets \text{Predict AMR position}$~ Sec.~\ref{sec:mlc_pos}
		\ENDFOR
		\RETURN $\hat{\underline{p}}^{1:t_{\mathrm{max}}}$
	\end{algorithmic}
\end{algorithm}
For the sake of brevity, we omit a detailed description of the \gls{KLD}-sampling algorithm and refer to \cite{prob_robotics, kld_sampling}.
The basic idea of \gls{KLD}-sampling is to adaptively draw new particles until the \gls{KLD} between the particle-based posterior approximation and the true posterior is below a given threshold with a specified probability.
The filter therefore uses many particles during the first few time steps, when the AMR position is completely unknown.
After resolving the initial global position ambiguity, the filter tracks the \gls{AMR} with far fewer particles.
We adapted the parameters to the range resolution, which leads to more particles at higher bandwidth.
The \gls{KLD} is below the threshold $\epsilon$ with probability $1-\delta$ \cite{prob_robotics, kld_sampling}, and we set both $\epsilon$ and $\delta$ to 0.05, 0.03, and 0.02 for $B=\SI{1}{GHz}$, \SI{2}{GHz}, and \SI{4}{GHz}, respectively.
The histogram bins of the algorithm have a size of \SI{0.2}{m} in $x$ and $y$ for \SI{1}{GHz} and \SI{2}{GHz}, of \SI{0.1}{m} for \SI{4}{GHz}, and of $5^\circ$ in the heading.
During tracking, the filter typically uses 500 to 1500 particles with \SI{1}{GHz} and \SI{2}{GHz} and 3000 to 4500 particles with \SI{4}{GHz}.

The outer loop in Algorithm~\ref{alg:MCL} iterates over all time steps $t=1,\,\dots,t_{\mathrm{max}}$ of the AMR trajectory.
At each time step, an empty set of particles $\mathcal{S}^t$ is initialized.
This set is filled with particles in the inner loop and used to predict the AMR position $\hat{\underline{p}}^t$ at the end of each time step.

The inner loop goes over the particles in $\mathcal{S}^t$.
At each iteration, a new particle pose is drawn from the previous set of particle poses in $\mathcal{S}^{t-1}$ with probability $w_s^{t-1}$.
New particles are drawn until the \gls{KLD}-sampling criterion, which is updated at the end of each inner loop iteration, tells us to stop.
Additionally, the number of particles is bounded by $N_{\mathrm{min}}=500$ and $N_{\mathrm{max}}$.
The lower bound $N_{\mathrm{min}}$ becomes active when the AMR has been tracked accurately over an extended period of time, where the \gls{KLD}-sampling criterion would require even fewer particles.
$N_{\mathrm{max}}$ is set depending on the room size and is always reached during the first time steps.
In the first iteration $t=1$, we use $N_{\mathrm{max}}$ particles that are randomly placed inside the room with a uniform prior for both 2D position and heading.

Then, the new particle pose $\underline{x}_s^t$ is predicted using \eqref{eq:prediction}.
At $t=1$, we assume zero AMR velocity.
This is followed by the computation of the particle's expected, idealized features $\mathcal{Z}_s^t$ for all of its visible LRPs using \eqref{eq:meas}.
We prune the set of possible associations between the expected LRP features $\mathcal{Z}_s^t$ of the particle and the detected features in $\mathcal{Z}_{\mathrm{rD}}^t$ by employing elliptical gating, i.e., only considering assignments of LRP features in $\mathcal{Z}_s^t$ with the features in $\mathcal{Z}_{\mathrm{rD}}^t$ if they are close in Mahalanobis distance.
Following this, LRP features in $\mathcal{Z}_s^t$ are assigned to their nearest-neighbor (NN) LRP feature in $\mathcal{Z}_{\mathrm{rD}}^t$.
The predicted LRP ranges of particle $s$ assigned to measured feature $k$ are denoted $\mathcal{A}_{s,k}^t$.
Given these \gls{NN} LRP feature assignments, we compute the unnormalized particle weight $\bar{w}_s^t$.
When the \gls{KLD} stop criterion is reached, the particle weights are normalized as $w_s^t$, the \gls{AMR} position $\hat{\underline{p}}^t$ is estimated with the highest-weighted particles in $\mathcal{S}^t$, and the next outer loop iteration starts.
Finally, the estimated AMR trajectory $\hat{\underline{p}}^{1:t_{\mathrm{max}}}$ (omitting the heading) is returned.

\subsection{Particle Pose Prediction}
\label{sec:mcl_propagation}
We employ a piecewise linear motion model $f$ \cite{ipin_pascal, ipin_sven}.
The pose propagation of particle $s$ is given as
\begin{equation}
	\label{eq:propagate_particles}
	\underline{x}^t_s =
	\underline{x}^{t-1}_s +
	\begin{bmatrix}
		\Delta d^{t-1}_s \cdot \cos(\theta^{t-1}_s + \Delta \theta_s^{t-1}/2) \\
		\Delta d^{t-1}_s \cdot \sin(\theta^{t-1}_s + \Delta \theta_s^{t-1}/2) \\
		\Delta \theta^{t-1}_{s}
	\end{bmatrix},
\end{equation}
where $\Delta d^{t-1}_s$ is a noisy propagation distance and $\Delta \theta_s^{t-1}$ is a noisy change in heading of particle $s$.
They are computed from the odometry and the process noise, as explained in the following.
The particle moves in the direction given by the mean of its old and new headings.
If a particle leaves the room, we project it back onto the closest point of $\Omega_{\mathrm{room}}$.

MCL requires inputs like odometry to its motion model.
Our demonstrator AMR currently provides no odometry.
We therefore simulate the odometry, both in the demonstrator and in the raytracing simulation, by adding noise to the true AMR motion.
We simulate one noisy odometry reading per time step, which is shared by all particles.
We draw an independent speed noise realization $\eta_{\mathrm{odo}}^{t-1}\sim\mathcal{N}(0,\left(\sigma_{\mathrm{odo}}^{t-1}\right)^2)$ with the standard deviation
\begin{equation}
	\sigma_{\mathrm{odo}}^{t-1} = \SI{1.0}{cm/s}+v_{\mathrm{abs}}^{t-1}/20.
\end{equation}
The constant term models velocity-independent errors like wheel encoder tick discretization.
The second term grows with the true absolute AMR velocity $v_{\mathrm{abs}}^{t-1}$ and models velocity-dependent errors, e.g., through increased slip.
The simulated, noisy AMR speed $\tilde{v}^{t-1}$ is the true speed $v_{\mathrm{abs}}^{t-1}$ plus $\eta_{\mathrm{odo}}^{t-1}$.
In the demonstrator, we approximate the true velocity with the distance between successive GG position estimates divided by the time $\Delta t$ between time steps.
In raytracing simulation, the true AMR velocity is known.
The noisy travel distance $\Delta d^{t-1}$ is the true distance plus $\eta_{\mathrm{odo}}^{t-1}\Delta t$, i.e., its standard deviation is $\sigma_d^{t-1}=\sigma_{\mathrm{odo}}^{t-1}\Delta t$.
Likewise, $\Delta \theta^{t-1}$ is the simulated true or GG's estimated change in heading plus a zero-mean, i.i.d. noise realization $\eta_\theta^{t-1}\sim\mathcal{N}(0,\sigma_\theta^2)$ with the standard deviation $\sigma_{\theta}=2^\circ$.
RadarLRP receives only this simulated odometry, while the absolute GG poses serve as reference.

The noisy control vector $\underline{u}^{t-1}=[\Delta d^{t-1}, \Delta \theta^{t-1}]^T$ shared by all particles is then used to propagate the pose of each particle $s$.
We assume we have knowledge about $\sigma_{\mathrm{odo}}$ and $\sigma_{\theta}$, e.g., from calibration or a data sheet.
To compensate for additional noise in the GG labels and to ensure sufficient particle spread, we inflate both by a factor of $1.5$ when drawing the noise samples for each particle.
Thus, the process noise vector of particle $s$ is $\underline{\eta}_s^{t-1}=[\eta_{s,d}^{t-1},\eta_{s,\theta}^{t-1}]^T$ with $\eta_{s,d}^{t-1}\sim\mathcal{N}(0,(1.5\tilde{\sigma}^{t-1}_{d})^2)$, $\eta_{s,\theta}^{t-1}\sim\mathcal{N}(0,(1.5\sigma_{\theta})^2)$, where $\tilde{\sigma}_d^{t-1}$ is $\sigma_d^{t-1}$ evaluated with the noisy speed $\tilde{v}^{t-1}$.
Therefore, in \eqref{eq:propagate_particles}, we use $\Delta d^{t-1}_{s}=\Delta d^{t-1}+ \eta_{s,d}^{t-1}$ and $\Delta \theta^{t-1}_{s}=\Delta\theta^{t-1}+ \eta_{s,\theta}^{t-1}$.

The time steps in raytracing simulation are separated by $\Delta t_{\mathrm{sim}}=\SI{100}{ms}$.
In the demonstrator and its simulated reproduction, we use $\Delta t_{\mathrm{demo}}=\SI{600}{ms}$ due to current hardware and software limitations.

\subsection{Particle Measurement Prediction}
\label{sec:mcl_meas}
The measurement function $h(\underline{x}_s^{t},\underline{v}_s^t, \underline{n}_s^{t})$ \eqref{eq:meas} produces the expected LRP feature set $\mathcal{Z}_s^t$ of particle $s$ via \eqref{eq:LRPrange} and \eqref{eq:LRPvelocity}, using the particle's position as the AMR position $\underline{p}$.
For this prediction, we set the measurement noise $\underline{n}_s^t$ to zero.
The measurement uncertainty is instead considered by the gating and the particle weight computation in Secs.~\ref{sec:gating_assignment} and~\ref{sec:mcl_weight}.

The particle pose $\underline{x}_s^t$, including the heading $\theta_s^t$, results from the prediction step in Sec.~\ref{sec:mcl_propagation}.
The expected relative LRP velocities in \eqref{eq:LRPvelocity} additionally require the particle velocity vector.
We compute it from the noisy travel distance $\Delta d_s^{t-1}$ per time step $\Delta t$ in the direction of the particle heading as $\underline{v}_s^t=[\frac{\Delta d_s^{t-1}}{\Delta t}\cos(\theta^t_{s}),\frac{\Delta d_s^{t-1}}{\Delta t}\sin(\theta^t_{s}), 0]^T$.

\subsection{Gating and LRP Assignment Problem}
\label{sec:gating_assignment}
We draw elliptical gates around feature vectors of a particle's assumed visible LRPs $\underline{m}_{s,j}^t=[r_{s,j}^t, v_{s,j}^t]^T\in\mathcal{Z}_s^t$.
If a measured feature vector $\underline{m}_{k}^t=[r_{k}^t, v_{k}^t]^T\in\mathcal{Z}_{\mathrm{rD}}^t$ lies in the validation region
\begin{equation}
	\label{eq:gating}
	G_{s,j}=\left\{\underline{m}_{k}^t:\ \underline{d}_{s,j,k}^T\Sigma^{-1}\underline{d}_{s,j,k}\leq \gamma\right\}
\end{equation}
defined by the threshold $\gamma$, it is considered for assignment.
The innovation is $\underline{d}_{s,j,k}=\underline{m}_{k}^t-\underline{m}_{s,j}^t=[r^t_k-r_{s,j}^t, v^t_k-v_{s,j}^t]^T$.
The threshold is induced from the gating probability $P_G$ \cite{jpda_shalom}, which gives $\gamma=-2\ln(1-P_G)$ for our 2D feature vectors.
The elliptical region follows from the comparison of the squared Mahalanobis distance in \eqref{eq:gating} with $\gamma$.
We set the covariance to $\Sigma=\diag(\sigma _r^2, \sigma_v^2)$ with $\sigma_r = \SI{5}{cm}+\Delta r$ and $\sigma_v = \SI{5}{cm/s}+\Delta v$.
We set the gating probability to $P_G=0.5$.
If the assumed covariance matrix is correct, a detected LRP feature falls within the corresponding LRP's gate with probability 0.5.
The combination of a low $P_G$ with inflated $\sigma_r$ and $\sigma_v$ has consequences for the particle weight computation, as explained in Sec.~\ref{sec:mcl_weight}.

Particle LRP features are then assigned to measured features inside their gate.
The assignment computation is carried out per particle and has to be fast.
Since LRPs may be unresolved, we further need to consider many-to-one assignments.
This eliminates basic versions of \gls{GNN} assignments \cite{jpda_shalom} or soft \gls{JPDA} assignments \cite{jpda_shalom}.
Hence, we employ hard \gls{NN} assignments, where multiple predicted LRP ranges $r_{s,j}^t$ of a particle may be assigned to the same measured range $r^t_k$.
They form the set $\mathcal{A}_{s,k}^t$ of predicted \gls{LRP} ranges assigned to detection $k$.
Within the 2D gate, we use only the range for the assignments and the following particle weight computation.
While relative velocity is crucial for LRP detection and gating-based outlier filtering, it depends not only on the AMR's position, but also on the noisy odometry.
Since we do not know the AMR motion with high precision, relying purely on range is more accurate.

Given a sufficient LRP recall, we assume that all visible LRPs are detected.
If multiple predicted LRP ranges are assigned to the same detection, we therefore treat them as unresolved LRPs that are merged in this detection.
If one of these LRPs is in fact undetected rather than merged, this assumption causes a larger modeling error, which we accept.

\subsection{Particle Weight Computation}
\label{sec:mcl_weight}
In \gls{MCL}, the positions of selected particles are later combined in a weighted manner (Sec.~\ref{sec:mlc_pos}).
The particle weight reflects the relevance of a particle $s$.
Given the set $\mathcal{J}_s$ of the indices of the $R_s=|\mathcal{J}_s|$ LRPs visible from the position of particle $s$, its unnormalized weight $\bar{w}_s^{t}$ is calculated as
\begin{equation}
	\label{eq:MCLweight}
	\begin{aligned}
		\bar{w}_s^{t} =\prod_{j\in\mathcal{J}_s}\kappa\cdot
		\begin{cases}
			\mathcal{N}(r_k^t;\bar{r}_{s,j}^t,\sigma_r^2),
			& \exists k: r^t_{s,j}\in\mathcal{A}_{s,k}^t, \\
			\frac{1}{\sqrt{2\pi\sigma_r^2}}\,e^{-\gamma/2},
			& \mathrm{else},
		\end{cases}
	\end{aligned}
\end{equation}
i.e., the product of $R_s$ factors, each taking the agreement of the expected and measured range of one LRP into account.
The upper case in \eqref{eq:MCLweight} models the case when the range $r_{s,j}^t$ of the particle's visible LRP $j$ is assigned to a measured range $r_k^t$, which is compared with the expected range $\bar{r}_{s,j}^t$. In case of one-to-one assignments, $\bar{r}_{s,j}^t = r_{s,j}^t$.
In case of many-to-one assignments, we use an expected, merged range computed by an arithmetic mean $\bar{r}_{s,j}^t=\frac{1}{|\mathcal{A}_{s,k}^t|}\sum_{r\in\mathcal{A}_{s,k}^t} r$ \cite{jpda_merged_many,sensor_resolution_models}.
We assume zero-mean i.i.d. Gaussian range measurement noise with standard deviation $\sigma_r$.
With a high \gls{SNR} of the LRP peak, LRPs are detected with sub-bin accuracy.
This occurs when there is no other LRP and little clutter in the LRP's neighborhood in the rD map.
By inflating $\sigma_r$ and $\sigma_v$ as above, we choose a broader Gaussian to increase robustness w.r.t. the critical case of LRP peaks getting skewed by other LRPs or clutter.
We refer to such mutual distortions of the LRP peaks in the rD map as LRP interactions.
Further, the LRP peaks get blurred in range when the AMR moves while collecting the rD map and in Doppler when it vibrates.
With the low $P_G=0.5$, the gating region is kept small despite high $\sigma_r$ and $\sigma_v$.
Therefore, only LRPs detected accurately are used for positioning.
In addition, the small gate limits the dynamic range of the Gaussian density values of the measured ranges inside the gate, which further stabilizes the filter.

We further multiply each Gaussian in the product \eqref{eq:MCLweight} by the factor $\kappa=\sqrt{2\pi\sigma_r^2}\,e^{\gamma/2}$.
A measured range that lies exactly on the gate with zero innovation in Doppler has the Gaussian density value $\frac{1}{\sqrt{2\pi\sigma_r^2}}\,e^{-\gamma/2}=1/\kappa$.
With $\kappa$, such a range scales the particle weight by a factor of 1, and every other measured range inside the gate by a factor between 1 and $e^{\gamma/2}=1/(1-P_G)=2$.
This makes the product of Gaussian densities in \eqref{eq:MCLweight} more robust w.r.t. the varying number of expected and assigned LRPs per particle.

A miss in detection produces the lower case in \eqref{eq:MCLweight}.
We model a missed LRP like a measured range that lies exactly on the gate with zero innovation in Doppler.
Hence, its factor cancels out with $\kappa$, i.e., a miss scales the particle weight by a factor of 1.
Particle weights are not further downscaled, as this may too quickly deplete particles when many LRPs are missed.

The above weight computation is susceptible to the high number of FAs when initializing the static AMR, where all static LRP and room reflections have zero Doppler.
This causes many wrong LRP assignments with FAs, and the product in \eqref{eq:MCLweight} overweights particles with more visible LRPs.
We resolved this issue with a warm-up period over the first 10 time steps, where only 4 visible LRPs with the lowest range difference w.r.t. detections are used for the particle weight computation.
Instead of $\bar{w}_s^{t}$, we use a compressed, unnormalized weight $\left(\bar{w}_s^{t}\right)^{\nu}$ to avoid harsh particle deletions too early.
The parameter ${\nu}$ is linearly increased from $0.1$ to $1.0$ during the first 10 time steps.
We further scale the standard deviations to $(2.1-\nu)\sigma_r$ and $(2.1-\nu)\sigma_v$, modeling the increased measurement errors at the start with little to no Doppler information to separate LRPs and clutter.

\subsection{Positioning}
\label{sec:mlc_pos}
For positioning, we use the robust mean estimator \cite{mcl_tutorial} from our initial study \cite{ipin_pascal}.
It uses the most likely mode of the posterior and reduces discretization errors by weighted averaging of particles.
We select at most the 50 highest-weighted particles in a neighborhood of \SI{0.3}{m} around the best particle.
The weighted mean of the 2D positions of those particles is $[\hat{x}^t, \hat{y}^t]^T$, and together with the known radar height $\zAMR$, the AMR position estimate is $\hat{\underline{p}}^t=[\hat{x}^t, \hat{y}^t, \zAMR]^T$.
Since our LRP detection and \gls{MCL} are not runtime optimized, we process the recorded data after the experiments (offline) instead of in real time on the AMR (online).
The offline evaluation does not capture positioning errors caused by the AMR's motion during online processing.

\section{Raytracing Simulator Calibration}
\label{sec:raytracing_tuning}
We calibrate our raytracing simulator with real data from some demonstrator experiments.
To better match the real data, we tune the radar transmit power, the baseband noise level, and the power ratio between octahedral and room reflections, since the material properties of the room surfaces, which we model as concrete, are unknown.
We further integrate a simple approximation of diffuse surface scattering, which the MATLAB raytracer lacks.
Half of the power of each room reflection ray is distributed among multiple additional rays.
We draw these rays such that their ranges and Doppler shifts scatter randomly around those of the original ray in the rD map.
This approximation replaces the 2D Gaussian blurring of the rD map in our previous work \cite{irs25}.

Fig.~\ref{fig:ray_tuning} compares real data (top row) with the calibrated simulation (bottom row) for one snapshot along a demonstrator AMR trajectory.
In reality, the clutter power is distributed more evenly across the rD map, as a comparison of Fig.~\ref{fig:rD_real} with Fig.~\ref{fig:rD_sim} shows.
This is due to the complexity of the real laboratory and the missing diffuse scattering in the MATLAB raytracer, which our simple approximation only partly compensates for.
The less uniform simulated clutter causes more \glspl{FA}, as the \gls{OS-CFAR} masks in Figs.~\ref{fig:cfar_real} and~\ref{fig:cfar_sim} show.
On the other hand, LRP peaks are sharper in simulation, which makes LRP detection in raytracing-simulated rD maps more accurate.
Further idealizations are that we neither simulate range and Doppler migration nor model the radar front end or RCS fluctuations \cite{irs25}.
Finally, the simulator treats LRPs as point targets.
This assumption is slightly violated when an LRP is not in the far field of the radar, e.g., when the AMR is close to a large reflector.

\section{Experiments}
\label{sec:exp}
We evaluate RadarLRP in two experiments.
The raytracing simulator, calibrated with real demonstrator data as described in Sec.~\ref{sec:raytracing_tuning}, enables controlled localization experiments with exact AMR position ground truth in a larger room than our laboratory.
In Experiment~1 (Sec.~\ref{sec:exp_sim}), we use it to study how the number of LRPs, clutter, and interactions between LRPs in the rD map affect the localization.
In Experiment~2 (Sec.~\ref{sec:results_demo}), we evaluate RadarLRP with real data from the demonstrator and investigate the effects of bandwidth and reflector size.
We also reproduce the demonstrator experiments in simulation to compare real and simulated results.

We distinguish the initialization, during which the MCL resolves the global ambiguity, from the subsequent tracking of the AMR.
In all experiments, we report the 2D positioning error, i.e., the Euclidean distance $\|\hat{\underline{p}}^t-\underline{p}^t\|$ between the estimated and the true AMR position, in terms of its mean, median, 95th percentile (P95), and maximum.
We run all real and simulated localization experiments with a fixed random seed, such that all experiments in the same room use identical initial particles and odometry noise samples.
We repeat every experiment with 5 such seeds of the particle filter, using the same radar data.
For each seed, we compute the error statistics over the evaluated time steps of all trajectories of an experiment.
We report the mean of these statistics over the 5 seeds, and Table~\ref{tab:errors_demo} also lists their standard deviation.

\begin{table*}[h!]
	\centering
	\setlength{\tabcolsep}{5pt}
	\caption{Objective values $f_1$ and $f_2$ (lower is better, Sec.~\ref{sec:model}) of the evaluated LRP placements and corresponding 2D positioning error statistics in \si{cm}. Errors are measured during tracking, i.e., starting at $t=31$ (after $30\cdot\Delta t_{\mathrm{demo}}=\SI{18}{s}$) in the demonstrator and its simulated reproductions, and at $t=51$ (after $50\cdot\Delta t_{\mathrm{sim}}=\SI{5}{s}$) in the other simulations. They are given as mean $\pm$ standard deviation over the 5 seeds.}
	\label{tab:errors_demo}
	\begin{tabular}{l r r r r r r}
		\toprule
		& $f_1$ & $f_2$ & Mean & Median & P95 & Max\\
		\midrule
		\multicolumn{7}{l}{Medium room, theoretical model (Fig.~\ref{fig:n_lrps_abstract})} \\
		\midrule
		8 LRPs & 0.3175 & 1.2174 & 2.75 $\pm$ 0.05 & 2.56 $\pm$ 0.08 & 5.42 $\pm$ 0.09 & 9.12 $\pm$ 0.83 \\
		10 LRPs & 0.2533 & 1.0975 & 2.39 $\pm$ 0.04 & 2.23 $\pm$ 0.04 & 4.73 $\pm$ 0.17 & 8.12 $\pm$ 1.05 \\
		12 LRPs & 0.1818 & 0.9988 & 2.14 $\pm$ 0.02 & 1.98 $\pm$ 0.02 & 4.35 $\pm$ 0.09 & 7.67 $\pm$ 1.02 \\
		14 LRPs & 0.1562 & 0.9241 & 1.96 $\pm$ 0.02 & 1.81 $\pm$ 0.02 & 3.91 $\pm$ 0.05 & 7.48 $\pm$ 1.19 \\
		16 LRPs & 0.1399 & 0.8730 & 1.81 $\pm$ 0.02 & 1.66 $\pm$ 0.03 & 3.63 $\pm$ 0.08 & 6.54 $\pm$ 0.51 \\
		18 LRPs & \textbf{0.1250} & \textbf{0.8225} & \textbf{1.67} $\pm$ 0.03 & \textbf{1.53} $\pm$ 0.03 & \textbf{3.38} $\pm$ 0.07 & \textbf{6.13} $\pm$ 0.75 \\
		\midrule
		\multicolumn{7}{l}{Medium room, simulation without clutter and $B=\SI{2}{GHz}$ (Fig.~\ref{fig:n_lrps_freespace})} \\
		\midrule
		8 LRPs & 0.3175 & 1.2174 & \textbf{0.55} $\pm$ 0.01 & \textbf{0.34} $\pm$ 0.01 & \textbf{1.79} $\pm$ 0.07 & 7.24 $\pm$ 0.27 \\
		10 LRPs & 0.2533 & 1.0975 & 0.62 $\pm$ 0.03 & \textbf{0.34} $\pm$ 0.01 & 2.40 $\pm$ 0.16 & 7.79 $\pm$ 1.88 \\
		12 LRPs & 0.1818 & 0.9988 & 0.73 $\pm$ 0.01 & 0.37 $\pm$ 0.00 & 2.92 $\pm$ 0.10 & 6.33 $\pm$ 0.92 \\
		14 LRPs & 0.1562 & 0.9241 & 0.72 $\pm$ 0.01 & 0.39 $\pm$ 0.01 & 2.56 $\pm$ 0.07 & \textbf{5.55} $\pm$ 0.64 \\
		16 LRPs & 0.1399 & 0.8730 & 0.73 $\pm$ 0.01 & 0.42 $\pm$ 0.01 & 2.43 $\pm$ 0.07 & 7.04 $\pm$ 0.43 \\
		18 LRPs & \textbf{0.1250} & \textbf{0.8225} & 0.72 $\pm$ 0.01 & 0.41 $\pm$ 0.01 & 2.49 $\pm$ 0.08 & 5.74 $\pm$ 0.34 \\
		\midrule
		\multicolumn{7}{l}{Medium room, simulation with clutter and $B=\SI{2}{GHz}$ (Fig.~\ref{fig:n_lrps_lab})} \\
		\midrule
		8 LRPs & 0.3175 & 1.2174 & \textbf{0.84} $\pm$ 0.02 & \textbf{0.45} $\pm$ 0.03 & 3.33 $\pm$ 0.05 & 7.69 $\pm$ 0.59 \\
		10 LRPs & 0.2533 & 1.0975 & 0.91 $\pm$ 0.04 & 0.47 $\pm$ 0.03 & 3.38 $\pm$ 0.09 & 7.04 $\pm$ 0.68 \\
		12 LRPs & 0.1818 & 0.9988 & 0.94 $\pm$ 0.02 & 0.48 $\pm$ 0.01 & 3.31 $\pm$ 0.09 & 6.58 $\pm$ 0.79 \\
		14 LRPs & 0.1562 & 0.9241 & 0.96 $\pm$ 0.02 & 0.60 $\pm$ 0.02 & 3.00 $\pm$ 0.07 & \textbf{5.97} $\pm$ 0.28 \\
		16 LRPs & 0.1399 & 0.8730 & 0.97 $\pm$ 0.02 & 0.64 $\pm$ 0.01 & \textbf{2.79} $\pm$ 0.11 & 7.37 $\pm$ 0.46 \\
		18 LRPs & \textbf{0.1250} & \textbf{0.8225} & 0.93 $\pm$ 0.02 & 0.58 $\pm$ 0.02 & 2.88 $\pm$ 0.07 & 6.12 $\pm$ 0.68 \\
		\midrule
		\multicolumn{7}{l}{Small room, demonstrator with small and large reflectors (Fig.~\ref{fig:demo_cdfs})} \\
		\midrule
		Small, \SI{1}{GHz} & 0.6061 & 1.7600 & 4.68 $\pm$ 0.23 & 3.30 $\pm$ 0.39 & 13.42 $\pm$ 1.08 & 19.30 $\pm$ 4.74 \\
		Small, \SI{2}{GHz} & 0.6061 & 1.7600 & 1.93 $\pm$ 0.09 & 1.42 $\pm$ 0.04 & 5.89 $\pm$ 0.41 & 8.80 $\pm$ 1.38 \\
		Small, \SI{4}{GHz} & 0.6061 & 1.7600 & \textbf{1.31} $\pm$ 0.35 & \textbf{1.00} $\pm$ 0.03 & \textbf{2.32} $\pm$ 0.26 & 13.13 $\pm$ 17.60 \\
		Large, \SI{1}{GHz} & 0.6061 & 1.7600 & 5.91 $\pm$ 1.75 & 2.83 $\pm$ 0.33 & 15.57 $\pm$ 2.48 & 66.75 $\pm$ 63.57 \\
		Large, \SI{2}{GHz} & 0.6061 & 1.7600 & 1.72 $\pm$ 0.24 & 1.27 $\pm$ 0.10 & 4.63 $\pm$ 1.01 & 8.98 $\pm$ 0.19 \\
		Large, \SI{4}{GHz} & 0.6061 & 1.7600 & 1.40 $\pm$ 0.06 & 1.07 $\pm$ 0.02 & 3.74 $\pm$ 1.01 & \textbf{8.72} $\pm$ 0.41 \\
		\midrule
		\multicolumn{7}{l}{Small room, simulated reproduction (Fig.~\ref{fig:demo_cdfs})} \\
		\midrule
		Clutter, \SI{1}{GHz} & 0.6061 & 1.7600 & 18.91 $\pm$ 2.70 & 5.52 $\pm$ 0.33 & 118.31 $\pm$ 16.88 & 173.67 $\pm$ 13.34 \\
		Clutter, \SI{2}{GHz} & 0.6061 & 1.7600 & 2.11 $\pm$ 0.11 & 0.71 $\pm$ 0.04 & 8.16 $\pm$ 0.48 & 14.70 $\pm$ 1.88 \\
		Clutter, \SI{4}{GHz} & 0.6061 & 1.7600 & \textbf{0.60} $\pm$ 0.06 & \textbf{0.22} $\pm$ 0.02 & \textbf{2.67} $\pm$ 0.92 & \textbf{6.96} $\pm$ 0.49 \\
		\bottomrule
	\end{tabular}
\end{table*}

\subsection{Experiment 1: Simulation}
\label{sec:exp_sim}
\subsubsection{Setup}
We use the L-shaped medium room of size $10\times10\times4$ m from Part~II \cite{radarlrp_part2}, i.e., a smaller version of the room shown in Fig.~\ref{fig:abstract_model}.
The LRPs are installed \SI{0.5}{m} below the ceiling, i.e., $\zLRP=\SI{3.5}{m}$, and the cone angle is set to $\alpha=65^{\circ}$ so that LRPs are detected with high recall.
The simulated LRPs are the small octahedral reflectors of our demonstrator with a side length of \SI{21.5}{cm} (Sec.~\ref{sec:results_demo}).
We simulate 10 random AMR trajectories with $t_{\mathrm{max}}=200$ time steps each.
These are the medium-room trajectories shown in the appendix of Part~II \cite{radarlrp_part2}.
The AMR starts at rest and accelerates linearly to its final speed of around $\SI{1.0}{m/s}$ within ten time steps.

We simulate baseband signals with chirps separated by $\SI{440}{\mu\mathrm{s}}$ with $B=\SI{2}{GHz}$, for which the simulated reproductions of the demonstrator experiments with clutter are most similar to the real data in mean and median error (Table~\ref{tab:errors_demo}).
The range resolution is $\Delta r=\frac{c}{2B}=\SI{7.5}{cm}$, where $c$ is the speed of light.
One rD map is computed from 128 chirps.
Hence, the \gls{CPI} has the duration $T_{\mathrm{CPI}}=128\cdot\SI{440}{\mu\mathrm{s}}\approx\SI{56}{ms}$.
At a carrier frequency of $f_c=\SI{60}{GHz}$, the wavelength is $\lambda=\frac{c}{f_c}\approx\SI{5}{mm}$, and the velocity resolution is $\Delta v=\frac{\lambda}{2T_{\mathrm{CPI}}}\approx\SI{4.4}{cm/s}$.
At its final speed of $\SI{1.0}{m/s}$, the AMR travels $\sim\SI{5.6}{cm}$ per CPI.
We use this fixed number of chirps as a trade-off between a short traversed distance per CPI at the final speed and more velocity resolution in the initial steps, where the AMR still accelerates.
To resolve this trade-off, we outline in Sec.~\ref{sec:discussion} an extension that adapts the chirp selection to the \gls{AMR} velocity.
In the worst case, the AMR drives straight towards, or away from, an LRP at the cone's edge, and the LRP range changes by $\SI{5.6}{cm}\cdot\cos(90^\circ-\alpha)\approx\SI{5.1}{cm}$ within one CPI.
In real rD maps, this range-cell migration blurs the LRP peaks, but our simulator does not model it and takes a snapshot with clean LRP peaks at the specified time (Sec.~\ref{sec:raytracing_tuning}).
Strictly speaking, the LRP peaks in an rD map are centered approximately around their range and Doppler values at half the \gls{CPI}. We ignore this delay in all experiments. The maximum number of MCL particles is $N_{\mathrm{max}}=\num{75000}$. 

We compare three levels of realism.
\emph{Clutter}: the raytracing simulation with room clutter, as in the real laboratory.
\emph{No clutter}: the raytracing simulation without clutter, but with noise, i.e., LRPs in free space.
\emph{Theoretical model}: instead of detections from simulated rD maps, we use the ideal LRP ranges and velocities of the theoretical model (Sec.~\ref{sec:model}). The LRP ranges and velocities are perturbed by i.i.d., zero-mean Gaussian noise with standard deviations \SI{5}{cm} and \SI{5}{cm/s}, respectively, without false alarms or missed detections.
The theoretical model detects each LRP independently and the unidentifiable LRPs only interact during LRP assignment.
Comparing the two raytracing simulations shows the effect of clutter.
The theoretical model serves as a reference without LRP interactions in the rD map.

We evaluate the LRP placements with the best objective value $f_2$ for 8 to 18 LRPs, optimized with the PSO algorithm from Part~II \cite{radarlrp_part2} (see also Sec.~\ref{sec:model}).
We measure the errors during tracking, i.e., from time step $t=51$ on, which is $50\cdot\Delta t_{\mathrm{sim}}=\SI{5}{s}$ and \SI{4.5}{m} after the start of a trajectory.

\subsubsection{Results}
\begin{figure*}[h!]
	\centering

	\subfloat[Theoretical model.]{%
		\includegraphics[width=0.31\textwidth]{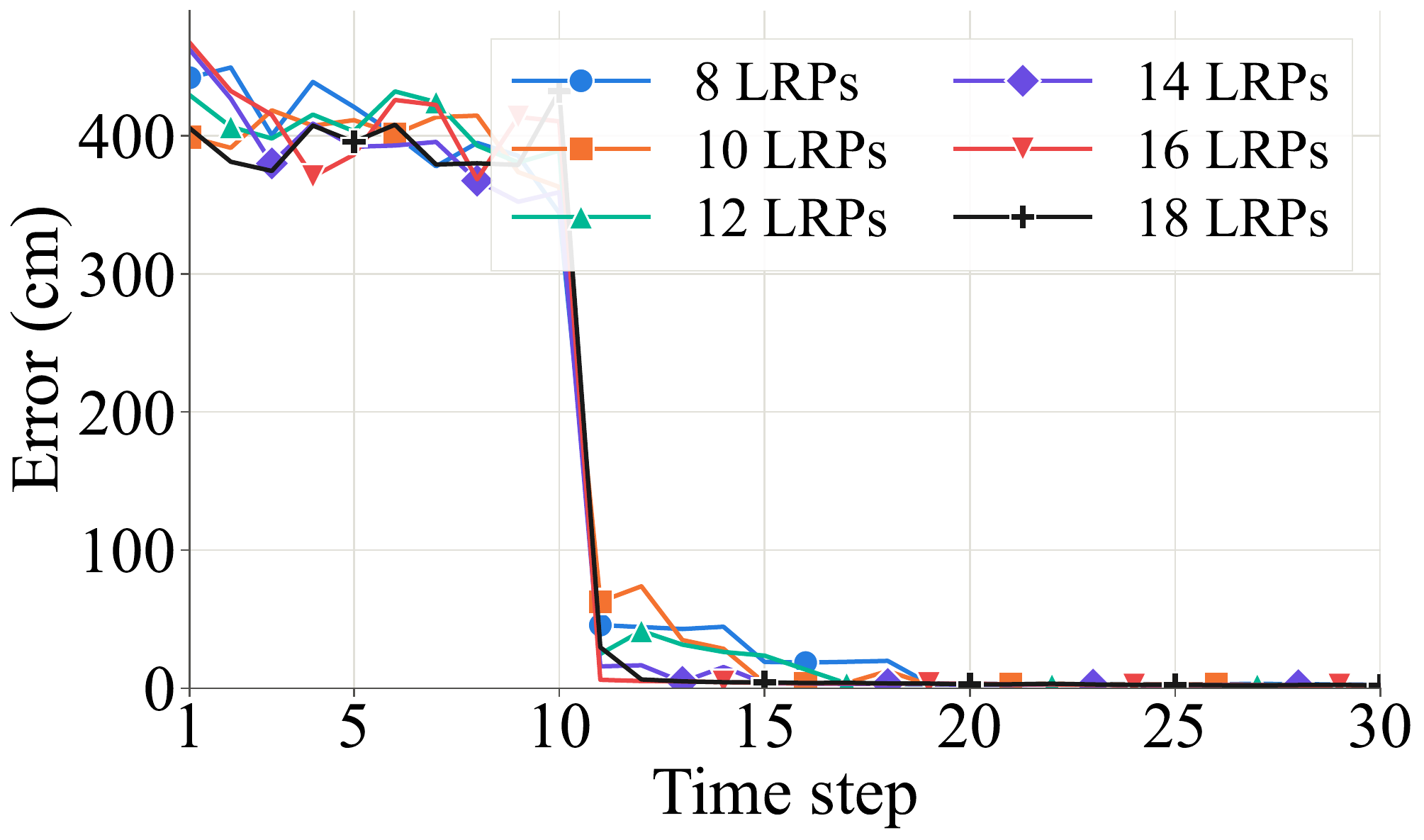}%
	\label{fig:n_lrps_abstract_time}
	}\hspace{0.02\textwidth}%
	\subfloat[No clutter.]{%
		\includegraphics[width=0.31\textwidth]{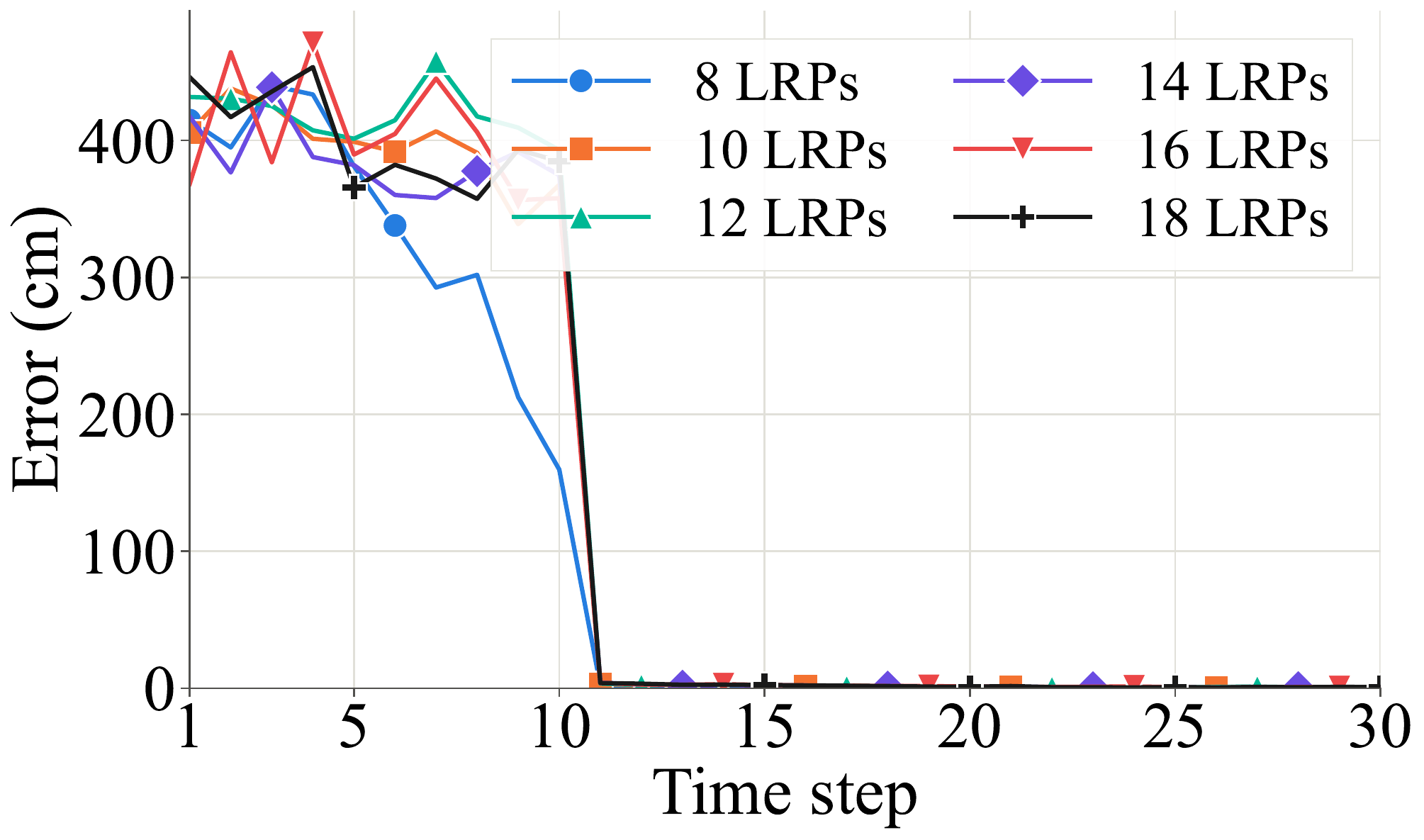}%
	\label{fig:n_lrps_freespace_time}
	}\hspace{0.02\textwidth}%
	\subfloat[Clutter.]{%
		\includegraphics[width=0.31\textwidth]{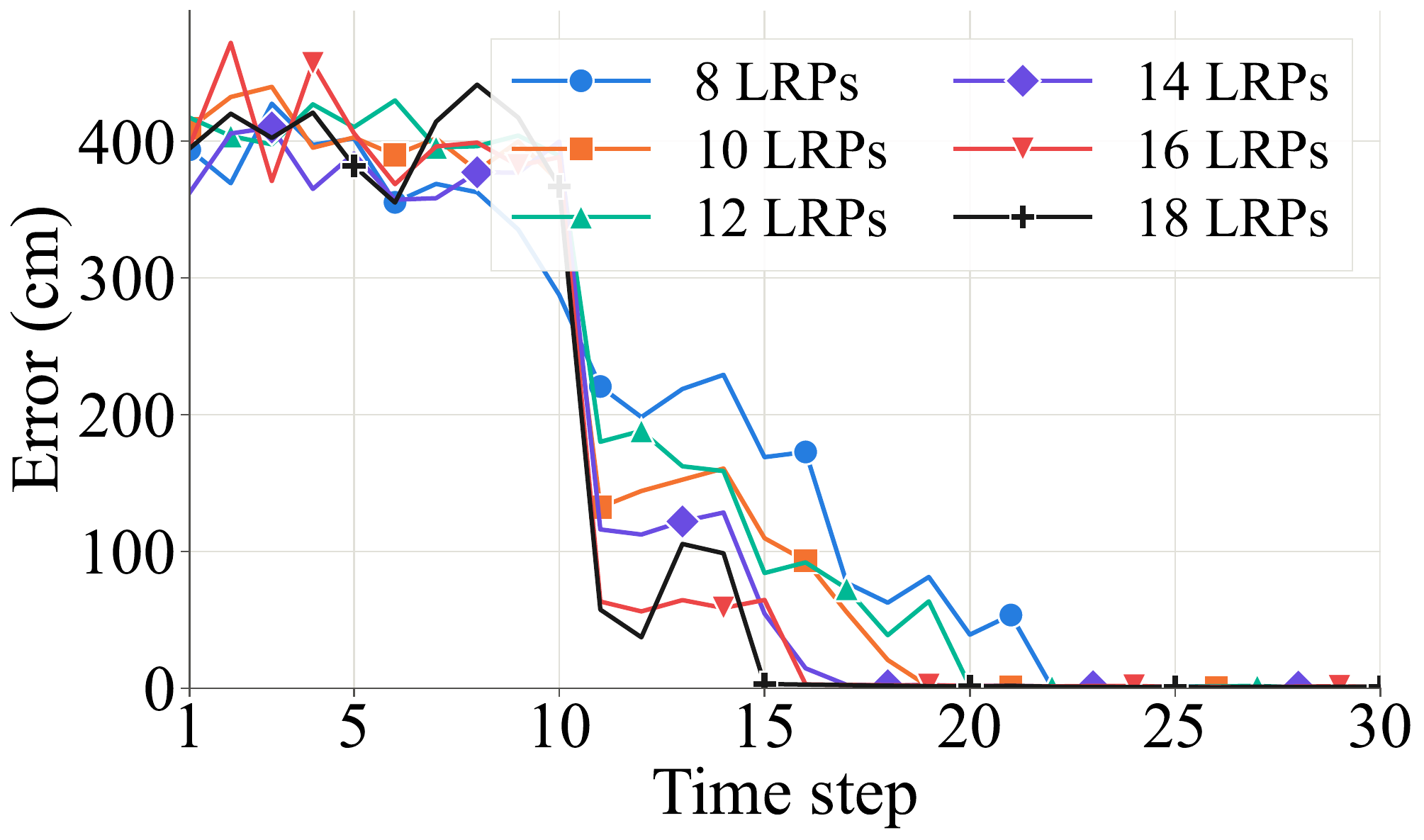}
	\label{fig:n_lrps_lab_time}
	}

	\caption{2D positioning error over the first 30 time steps ($30\cdot\Delta t_{\mathrm{sim}}=\SI{3}{s}$) in the medium room simulation for different numbers of LRPs. Each curve is the mean over the 5 seeds and the 10 trajectories.}

	\label{fig:time_medium_nlrps}
\end{figure*}

Fig.~\ref{fig:time_medium_nlrps} shows the positioning error over the first 30 time steps, i.e., over the first \SI{3}{s}.
At $t=1$, the mean error is around \SI{4}{m} due to unresolved global ambiguities.
The mean error drops sharply at $t=11$, directly after the MCL's warm-up period (Sec.~\ref{sec:mcl_weight}).
In the theoretical model (Fig.~\ref{fig:n_lrps_abstract_time}), placements with fewer LRPs generally require more time steps to resolve the ambiguity.
This is expected, as the placements with more LRPs have a lower ambiguity objective $f_1$ (Table~\ref{tab:errors_demo}).
In simulation without clutter (Fig.~\ref{fig:n_lrps_freespace_time}), the mean error stays below \SI{10}{cm} from $t=11$ on with all placements.
With clutter (Fig.~\ref{fig:n_lrps_lab_time}), resolving the ambiguity takes considerably longer than without clutter.
With many \glspl{FA} from clutter, the mean error stays below \SI{10}{cm} from $t=15$ on with 18 LRPs and from $t=22$ on with 8 LRPs.
When clutter becomes the limiting factor, more LRPs thus tend to shorten the AMR initialization phase.

\begin{figure*}[h!]
	\centering

	\subfloat[Theoretical model.]{%
		\includegraphics[width=0.31\textwidth]{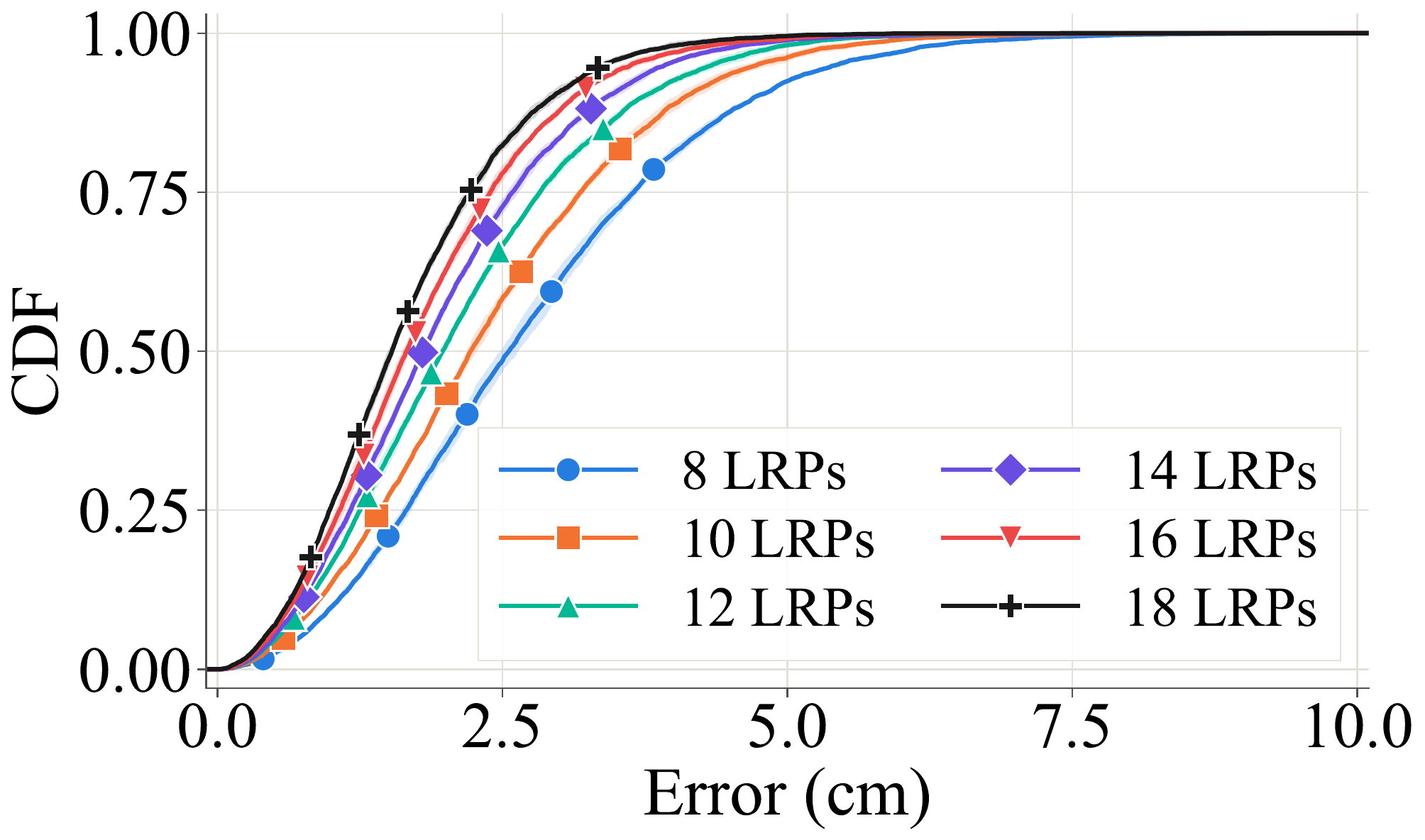}%
	\label{fig:n_lrps_abstract}
	}\hspace{0.02\textwidth}%
	\subfloat[No clutter.]{%
		\includegraphics[width=0.31\textwidth]{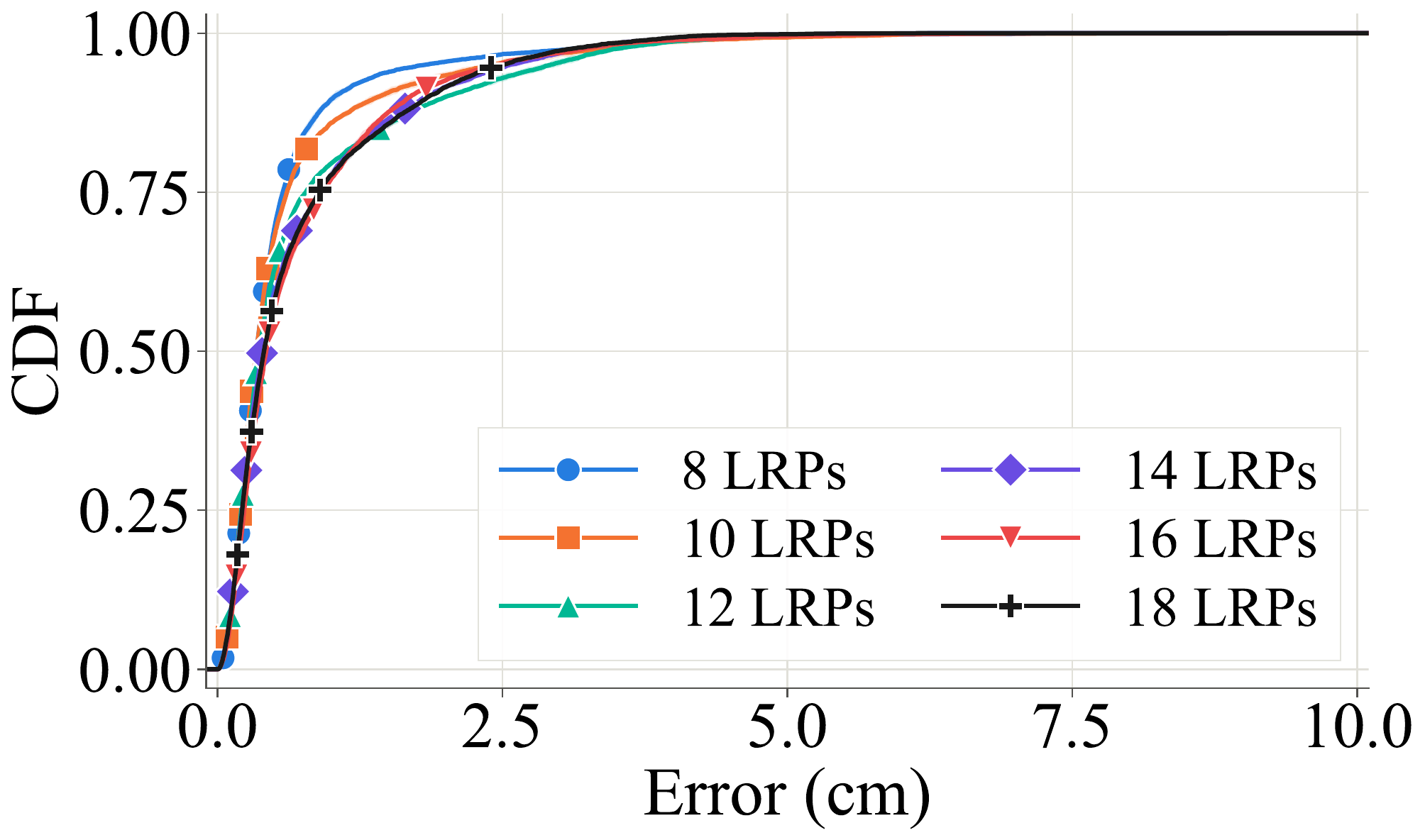}%
	\label{fig:n_lrps_freespace}
	}\hspace{0.02\textwidth}%
	\subfloat[Clutter.]{%
		\includegraphics[width=0.31\textwidth]{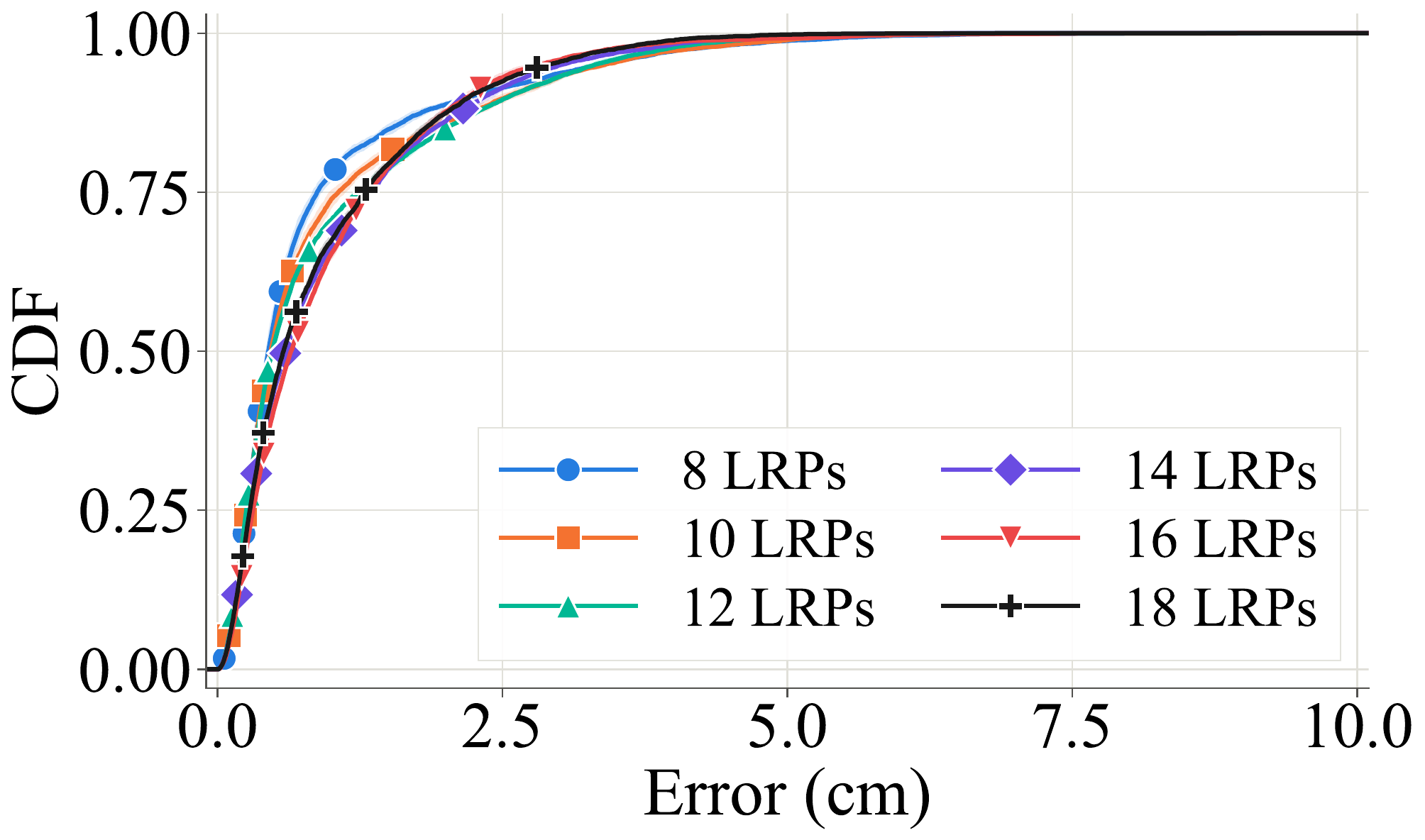}
	\label{fig:n_lrps_lab}
	}

	\caption{\Glspl{CDF} of 2D positioning errors during tracking in the medium room simulation for different numbers of LRPs. For each number of LRPs, we use the placement with the best $f_2$ of the selected PSO run from Part~II \cite{radarlrp_part2}. The curves are averaged over the 5 seeds, and the shaded bands show $\pm$ one standard deviation.}

	\label{fig:cdf_medium_nlrps}
\end{figure*}

Fig.~\ref{fig:cdf_medium_nlrps} shows the \glspl{CDF} of the 2D positioning errors during tracking, and Table~\ref{tab:errors_demo} lists the error statistics.
With the theoretical model in Fig.~\ref{fig:n_lrps_abstract}, more LRPs give overall better results.
In the raytracing simulation with clutter (Fig.~\ref{fig:n_lrps_lab}), more LRPs slightly improve the high-error percentiles.
With more LRPs, large errors, e.g., from multiple missed LRPs caused by clutter, are easier to avoid.
Without clutter (Fig.~\ref{fig:n_lrps_freespace}), the P95 error is lowest with 8 LRPs (Table~\ref{tab:errors_demo}).

In both raytracing simulations, the mean and the median error do not decrease with the number of LRPs (Table~\ref{tab:errors_demo}).
They are lowest with 8 LRPs and up to \SI{0.2}{cm} higher with 10 to 18 LRPs.
We suspect that LRP interactions, which occur more often with more LRPs, cause LRP ranging errors, which are neither captured by $f_1$ nor by $f_2$.

\subsection{Experiment 2: Demonstrator}
\label{sec:results_demo}
\subsubsection{Setup}
Our laboratory corresponds to the small room of size $3\times4\times2.5$ m in Part~II \cite{radarlrp_part2}. The maximum particle count is reduced to $N_{\mathrm{max}}=\num{15000}$.
We install four small LRPs of side length \SI{21.5}{cm} at the height $\zLRP=\SI{2.0}{m}$ in an LRP placement optimized for $f_1$ with the PSO algorithm of Part~II \cite{radarlrp_part2}, shown in Fig.~\ref{fig:demo}.
We drive 10 different trajectories, and our reference system \gls{GG} \cite{GG}, visible in Fig.~\ref{fig:demo}, labels the true AMR position and heading.
\Gls{GG} achieves mm accuracy with a static AMR, but its accuracy is currently limited during motion due to vibrations of the GG system \cite{GG}.
We assume that most GG label errors during motion are below \SI{1.5}{cm}.

For the bandwidth comparisons, we use $B\in\left\{\SI{1}{GHz},\SI{2}{GHz},\SI{4}{GHz}\right\}$.
The respective range resolutions are $\Delta r=\frac{c}{2B}\in\left\{\SI{15.0}{cm},\SI{7.5}{cm},\SI{3.75}{cm}\right\}$.
All range resolutions are larger than the assumed GG label error.
To use identical AMR trajectories for all bandwidths, which is difficult to realize in repeated experiments, we record the real chirps with $B=\SI{4}{GHz}$ and shorten them afterwards.
We keep only the first half or the first quarter of the fast-time samples of each chirp, which reduces the chirp duration and, with the unchanged chirp slope, the bandwidth to \SI{2}{GHz} or \SI{1}{GHz}.
Since shortening the chirps reduces the \gls{SNR}, it slightly degrades the positioning results with $B=\SI{2}{GHz}$ and $B=\SI{1}{GHz}$ with real data.
The radar's sampled bandwidth is only \SI{3.969}{GHz} due to a sampling delay after the ramp start.
The detected LRP ranges are \SI{0.5}{cm} longer on average than expected from the GG labels, and we subtract this constant in all demonstrator experiments.
In simulation, lower bandwidth is achieved by reducing the chirp slope instead of the chirp duration.

We repeat the experiments with larger octahedral reflectors of side length \SI{34}{cm} instead of \SI{21.5}{cm} (see Fig.~\ref{fig:demo}), whose RCS is around 6 times larger than that of the small reflectors.
After changing the reflectors, we had to record 10 new, independent trajectories.
This gives a second set of independent measurements for the bandwidth comparison, but makes the comparison between reflector sizes less direct.

In the demonstrator, we record 227 chirps separated by $\SI{440}{\mu\mathrm{s}}$ per rD map, which is the maximum number of chirps we were able to collect with the radar at $B=\SI{4}{GHz}$.
The resulting \gls{CPI} of $T_{\mathrm{CPI}}=227\cdot\SI{440}{\mu\mathrm{s}}\approx\SI{100}{ms}$ gives the velocity resolution $\Delta v\approx\SI{2.5}{cm/s}$.
The demonstrator AMR is slower than the simulated AMR and moves with a maximum velocity of $\sim\SI{40}{cm/s}$, i.e., it travels at most \SI{4}{cm} per CPI.
With the cone angle $\alpha=65^{\circ}$, this leaves a worst-case range-cell migration of $\SI{4}{cm}\cdot\cos(90^\circ-\alpha)\approx\SI{3.6}{cm}$ (cf.\ Sec.~\ref{sec:exp_sim}).

We reproduce the demonstrator experiments with raytracing-simulated baseband signals, both with clutter, as in the real laboratory, and without clutter.
As in the demonstrator, one rD map of the reproductions is computed from 227 chirps.
The reproduction without clutter gives an idealized lower bound on the positioning errors.
We simulate only the small LRPs using the 10 trajectories recorded with them and compare the results with the measurements for both reflector sizes.
For the real trajectories, we exclude the first 30 time steps ($30\cdot\Delta t_{\mathrm{demo}}=\SI{18}{s}$) from the error statistics, as the particle filter may still be resolving the global ambiguity.
In this time, the slower demonstrator AMR drives \SI{4.7}{m} on average, similar to the \SI{4.5}{m} before $t=51$ in the simulations (Sec.~\ref{sec:exp_sim}).
We also omit the last two time steps of each trajectory, in which the AMR may shake as it decelerates, and treat the simulated reproductions in the same way.
This leaves 56 time steps from 10 trajectories with the small reflectors and 46 time steps from 8 trajectories with the large reflectors.
The P95 and maximum errors are sensitive to individual time steps.
The published data include videos of the demonstrator experiments and of the simulated reproductions with clutter for a better visual comparison.

\subsubsection{Results}
\label{sec:results_demo_res}
\begin{figure}[h!]
	\centering{
		\includegraphics[width=0.48\textwidth]{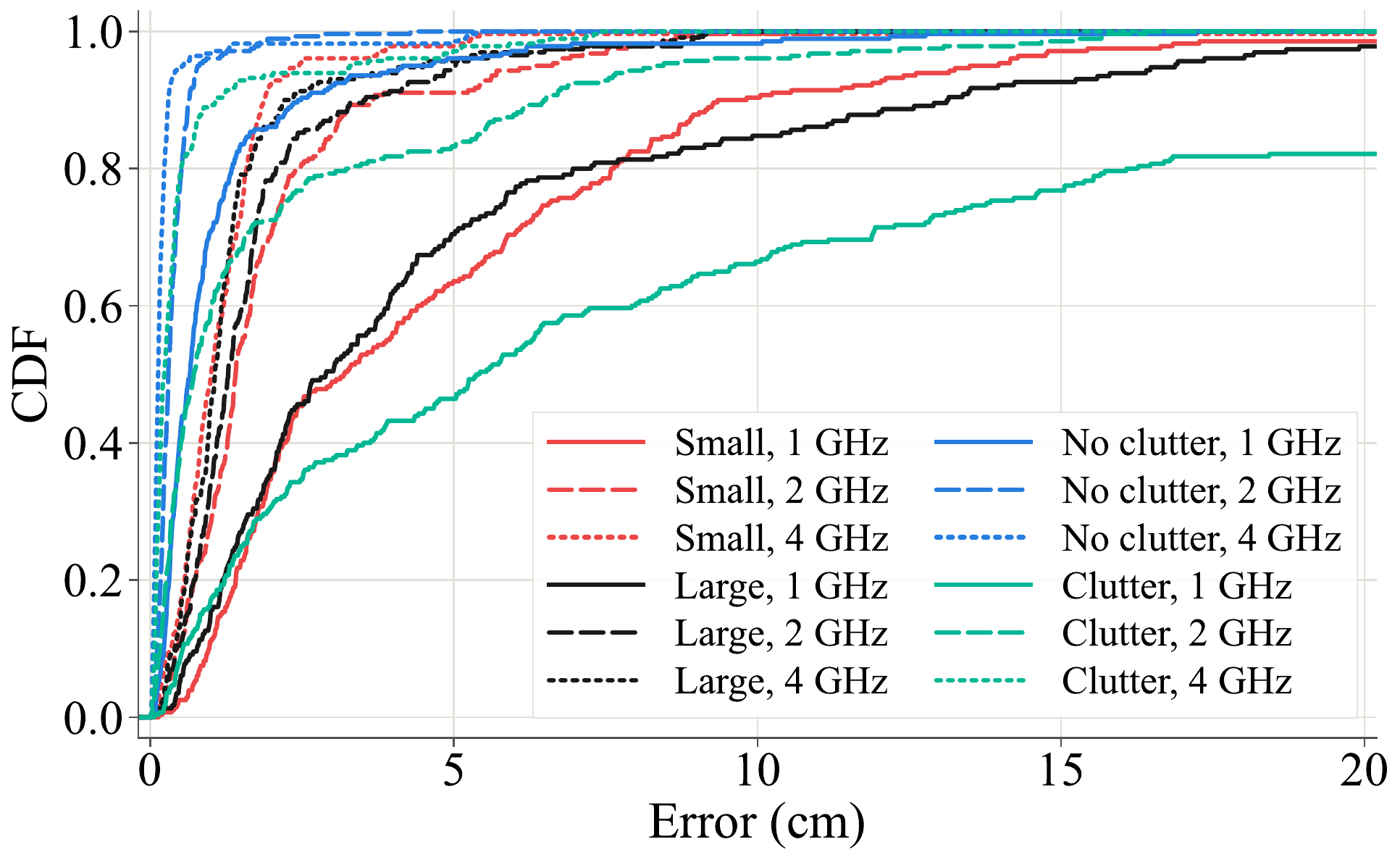}
		\caption{\glspl{CDF} of 2D positioning error for the demonstrator experiments with small (red) and large (black) LRPs. Their reproductions in raytracing simulation are shown with clutter (green) and, as a best case, without clutter but with noise (blue). All curves are averaged over the 5 seeds.}
		\label{fig:demo_cdfs}
	}
\end{figure}

Fig.~\ref{fig:demo_cdfs} shows the \glspl{CDF} of the 2D positioning errors during tracking, and Table~\ref{tab:errors_demo} lists the error statistics together with the $f_1$ and $f_2$ values of the employed LRP placement.
``Small'' and ``large'' denote the real experiments with the two reflector sizes.

\emph{Bandwidth:}
Fig.~\ref{fig:demo_cdfs} shows that a larger bandwidth improves the localization in all scenarios due to the finer range resolution. In all trajectories, the MCL finds the true AMR position. The mean positioning errors of the real experiments are in the sub-dm range. The clutter simulation with $B=\SI{1}{GHz}$ has a mean error above \SI{10}{cm}, caused by a few outliers where the MCL particles have not converged to one mode around the true AMR position after 30 time steps.
With $B=\SI{4}{GHz}$, RadarLRP achieves mean positioning errors below \SI{2}{cm} and median errors between \SI{1.00}{cm} and \SI{1.07}{cm}.
The median best represents the typical tracking performance, as it is robust to these outliers.

\emph{Reflector size:}
Despite their larger RCS, the large reflectors do not consistently yield smaller positioning errors across the bandwidths (Table~\ref{tab:errors_demo}).
At each bandwidth, the difference between the two median errors is smaller than the standard deviation of the trajectory medians for either reflector size.
A likely reason is that the SNR of the LRP peaks is typically high even with the small reflectors, leaving little to gain from a larger RCS.

\emph{Real vs. simulated data:}
Raytracing-simulated baseband signals yield sub-cm median errors with $B=\SI{2}{GHz}$ and $B=\SI{4}{GHz}$.
In terms of mean and median errors, real and simulated results are closest with $B=\SI{2}{GHz}$.
Compared with the real results with the large reflectors, the simulated median errors are $\SI{0.56}{cm}$ lower with $B=\SI{2}{GHz}$ and $\SI{0.85}{cm}$ lower with $B=\SI{4}{GHz}$.
With the small reflectors, the differences are $\SI{0.71}{cm}$ and $\SI{0.78}{cm}$, respectively.

This gap between real and simulated results is expected.
Our raytracing simulation produces sharp LRP peaks without blurring and hence more accurate LRP detection (Sec.~\ref{sec:raytracing_tuning}), and the real LRP positions contain errors in the low mm range due to our LRP installation.
We observed no visible outliers in the GG trajectories, and the GG LRP range labels align well with the measured LRP peaks (Fig.~\ref{fig:rD_real}).
The sharp simulated LRP peaks also explain why the simulated errors decrease more strongly with bandwidth than the real ones. With $B=\SI{1}{GHz}$, the simulated results are worse than in reality because the simulated clutter is more dominant.

The demonstrator errors include the spatial inaccuracy of the LRP installation and the GG label errors, whereas the simulation lacks real-world effects such as rD map distortions.
We therefore consider it plausible that RadarLRP's median positioning error with $B=\SI{2}{GHz}$ and $B=\SI{4}{GHz}$ lies between the demonstrator results and the simulated reproduction results.

\section{Discussion}
\label{sec:discussion}
Despite the progress presented here, we outline below several future research directions and open issues for RadarLRP.

\textbf{Cost and scalability:}
We use the number of LRPs as a measure of the infrastructure cost.
The optimized LRP placement in Part~II \cite{radarlrp_part2} requires 4 LRPs in the small laboratory and 8 LRPs in an L-shaped room of $10\times10$~m.
In the $20\times20$~m L-shaped room, which has 25 times the floor area of the laboratory, the smallest feasible placement found in Part~II \cite{radarlrp_part2} has 12 LRPs.
At a given mounting height and cone angle, the visibility radius $r_{\mathrm{disk}}$ (Sec.~\ref{sec:model}) is fixed, and we expect the number of LRPs to grow approximately linearly with the floor area, like the chessboard of \gls{GG}.
At prices of around $\$20$ per small LRP and $\$10$ per m$^2$ of chessboard floor, the 12 LRPs of the large room cost $\$240$ and a chessboard floor of size \SI{300}{m^2} costs $\$3000$.
Both prices can be reduced, e.g., with self-made reflectors, and the cost of installation is not included.
In our rooms, the growth is sublinear, since the LRPs in the larger rooms are mounted higher, which increases $r_{\mathrm{disk}}$ in our model, and even the small laboratory needs at least four LRPs to satisfy the visibility constraint.
Irregular room shapes and objects that block the \gls{LOS} may require additional LRPs to ensure four visible LRPs at every evaluated AMR position.
With the passive LRPs mounted on the ceiling, RadarLRP is non-intrusive to the floor on which the AMRs operate and keeps it free of position references.

\textbf{Hardware:}
A multi-channel radar system reduces fingerprint ambiguity and requires overall fewer and smaller LRPs by directing the transmitted power towards LRPs, at the price of a higher hardware and radar signal processing complexity.
The additional angle information improves the separation of individual LRPs and clutter, and thus the LRP ranging accuracy.
Other passive retro-reflectors and optimum LRP RCS for specific environments can be studied to reduce the LRP size and improve the LRP detectability. An optimized, more isotropic radar antenna enables LRP detection at lower elevation, hence larger distance. To eliminate the global fingerprint ambiguity problem, our passive, unidentifiable LRPs could be combined with a few identifiable, active tags. For example, Doppler tags \cite{dopplertag2} can be smoothly integrated, as they also use standard rD processing.

\textbf{Adaptive Doppler processing:}
In future work, the Doppler axis should be adaptively rescaled proportional to the AMR velocity. This does not require changing the chirp waveform or increasing the \gls{FFT} cost. If the AMR halves its speed, one may record twice as many chirps to double the velocity resolution and drop every second chirp to halve the maximum velocity. Applying the Doppler \gls{FFT} to those adaptive slow-time samples keeps LRPs spread out in the Doppler dimension. In addition, the AMR's traversed distance during one \gls{CPI} remains approximately constant.
At high speed, this reduces range-cell migration.

\textbf{Outlier filtering:}
Experiment~1 suggests that interactions between LRPs in the rD map contribute to the higher localization errors with more LRPs (Sec.~\ref{sec:exp_sim}).
Besides reducing such interactions in the LRP placement \cite{radarlrp_part2}, an extended outlier filtering logic could identify which LRPs are detected with low \gls{SNR} and exclude them from the localization.

\textbf{Post-processing:}
Our reported errors are raw MCL position outputs from the robust mean estimator. After the MCL particles converge to one mode around the true AMR position, one could avoid the majority of large errors by post-processing the MCL outputs, e.g., through Kalman filtering.

\textbf{Real-time processing:}
RadarLRP's real-time capability needs to be tested. Besides a highly parallelized MCL implementation in a faster programming language than Python, various algorithmic extensions are possible. The LRP visibility computation should be done by look-up from a pre-computed LRP visibility grid map. Feedback from the particle filter to the LRP detection could exclude the majority of rD bins to test for LRPs with \gls{OS-CFAR}. As the AMR and the MCL particles move a small distance between time steps, only rD bins that were inside or close to the accumulated gating region of all particles' expected visible LRPs in the previous time step have to be tested. This area is a small subset of the whole rD map, especially once the MCL tracks the AMR and all particles expect similar LRP features. Once it is in tracking mode, a Gaussian mixture representation with fewer components than particles in MCL might also suffice for localization. By adding well-calibrated odometry, the AMR localization can be further simplified and its real-time accuracy can be improved.

\textbf{Non-empty rooms:}
Our theoretical model currently assumes an empty room, where only the walls can block the \gls{LOS} between the radar and the LRPs.
LRP occlusion by objects in the room has not been studied yet.

\textbf{Interference mitigation:}
The issue of interference mitigation when multiple AMRs share the same room remains open.
To not limit the bandwidth, diversity in time or waveform is a possible strategy.

\textbf{RadarLRP SLAM:}
Finally, one could treat room reflections not only as FAs, but as potential, additional position references. Positions of room scatterers like other corners that repeatedly show up as sharp peaks in the rD map could be estimated and fused with the LRP map. A \gls{SLAM} extension with LRPs at known (or unknown) positions comes at higher computational cost, but might enhance robustness, especially under so far unstudied LRP occlusion. It further increases the range of potential RadarLRP applications. With visual \gls{SLAM}, such approaches are already explored \cite{SLAM_UcoSLAM}.

\section{Conclusion}
\label{sec:con}
We presented the detection and localization framework of our \gls{CS} radar-based \gls{IPS} RadarLRP.
RadarLRP's working in reality has been demonstrated in our laboratory with a \gls{CS} radar and octahedral corner reflectors as LRP position references.
Low to medium cm median accuracy was achieved with range resolutions between $\SI{3.75}{cm}$ and $\SI{15}{cm}$ (bandwidths between \SI{4}{GHz} and \SI{1}{GHz}).
At \SI{4}{GHz}, the median positioning error was around \SI{1}{cm}.

Our raytracing simulator, calibrated with real data, enabled controlled localization experiments with exact ground truth in a larger room.
Our experiments suggest that interactions of LRPs with clutter and other LRPs in the rD maps contribute to the localization error.
Using more LRPs did not notably improve the median localization error, even without clutter.
With clutter, however, more LRPs tended to shorten the initialization and slightly improve the high-error percentiles.

\section*{Acknowledgment}
We thank our colleague Pascal Schlachter for his initial work on the RadarLRP system.

The authors acknowledge that ChatGPT and Claude were used to test ideas in code, to extend and review the published repository, for additional literature research, and to draft and improve text in all sections.
The authors reviewed and edited all generated text and code and take full responsibility for the content of this article.

\section*{References}
\bibliographystyle{IEEEtran}
\bibliography{ref}
\vspace{11pt}
\begin{IEEEbiography}[{\includegraphics[width=1in,height=1.25in,clip,keepaspectratio]{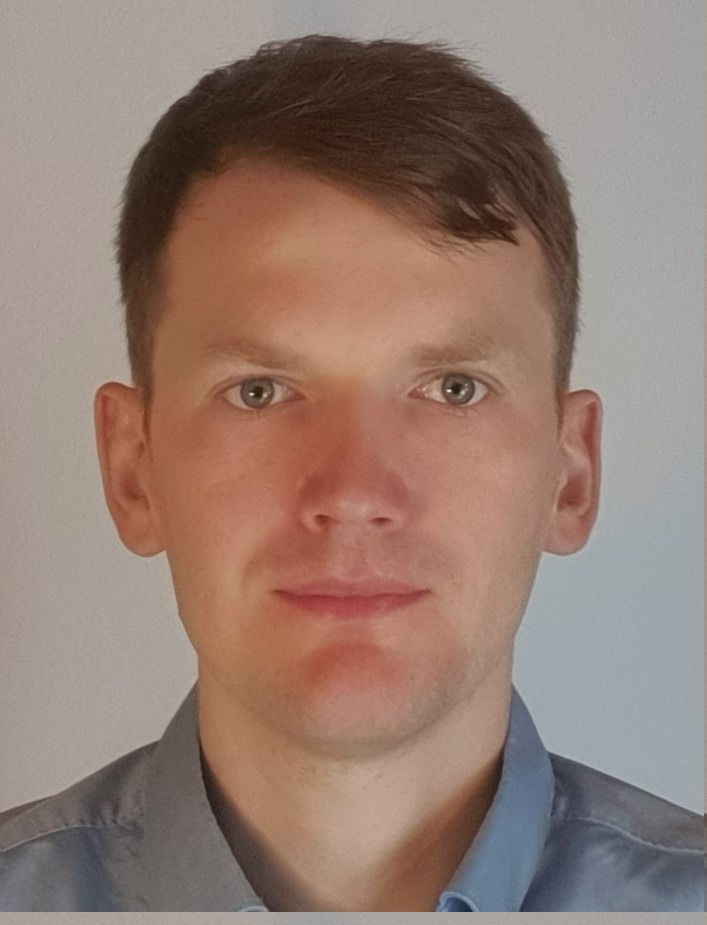}}]{Sven Hinderer}
	received the B.Sc. and M.Sc. degrees in electrical engineering and information technology from the University of Stuttgart in 2015 and 2018, respectively. From 2019 to 2022, he was with Fraunhofer FHR, Wachtberg, Germany, studying the application of deep learning in passive surveillance. Since 2022, he has been with the Institute of Signal Processing and System Theory, University of Stuttgart, Germany, pursuing his Ph.D. in low-cost indoor localization. His research interests include localization and tracking, machine learning, radar, audio, and computer vision.
\end{IEEEbiography}
\begin{IEEEbiography}[{\includegraphics[width=1in,height=1.25in,clip,keepaspectratio]{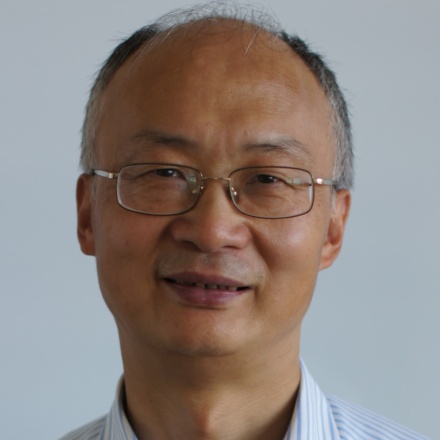}}]{Bin Yang}(Senior Member, IEEE) received the
	Dipl.-Ing. and Ph.D. degrees in electrical engineering in Germany. He is a Full Professor and
	the head of the Institute of Signal Processing and System Theory, University of Stuttgart,
	Germany. His research interests include methods
	and algorithms of statistical signal processing,
	machine learning, and in particular deep learning.
	The research spectrum covers discriminative models, generative models, self-supervised learning,
	domain adaptation, anomaly detection, and causal reasoning, in connection
	with a variety of applications like medical imaging, autonomous driving,
	radar, speech, localization, and semiconductor test.
\end{IEEEbiography}

\end{document}

%% file: preamble.tex
\usepackage{amsmath,amsfonts}
\usepackage{algorithmic}
\usepackage{algorithm}
\usepackage{array}
\usepackage[caption=false,font=footnotesize,labelfont=rm,textfont=rm]{subfig} 
\usepackage{textcomp}
\usepackage{stfloats}
\usepackage{url}
\usepackage{graphicx}
\usepackage{cite}
\usepackage{amssymb}
\usepackage{xcolor}
\usepackage[acronym]{glossaries}
\usepackage{hyperref}
\hypersetup{hidelinks}
\usepackage{orcidlink}
\usepackage{booktabs} 
\usepackage{siunitx}

\makeatletter
\def\fnum@figure{{\color{subsectioncolor}\sf Fig.~\thefigure}}
\def\fnum@table{{\color{subsectioncolor}\sf TABLE~\thetable}}
\makeatother
\DeclareMathOperator{\diag}{diag}

\newcommand{\zAMR}{z_{\mathrm{AMR}}}
\newcommand{\zLRP}{z_{\mathrm{LRP}}}

\newacronym{GNSS}{GNSS}{global navigation satellite system}
\newacronym{ISM}{ISM}{industrial, scientific and medical}
\newacronym{BLE}{BLE}{Bluetooth low energy}
\newacronym{TOA}{TOA}{time of arrival}
\newacronym{TDOA}{TDOA}{time difference of arrival}
\newacronym{AOA}{AOA}{angle of arrival}
\newacronym{RF}{RF}{radio frequency}
\newacronym{SNR}{SNR}{signal-to-noise ratio}
\newacronym{FFT}{FFT}{fast Fourier transform}
\newacronym{FMCW}{FMCW}{frequency-modulated continuous-wave}
\newacronym{CPI}{CPI}{coherent processing interval}
\newacronym{CS}{CS}{chirp-sequence}
\newacronym{CFAR}{CFAR}{constant false-alarm rate}
\newacronym{OS-CFAR}{OS-CFAR}{ordered statistic constant false-alarm rate}
\newacronym{rD}{rD}{range-Doppler}
\newacronym{RCS}{RCS}{radar cross section}
\newacronym{FA}{FA}{false alarm}
\newacronym{LiDAR}{LiDAR}{light detection and ranging}
\newacronym{CUT}{CUT}{cell under test}
\newacronym{MLAT}{MLAT}{multilateration}
\newacronym{UWB}{UWB}{ultra-wideband}
\newacronym{PSO}{PSO}{particle swarm optimization}
\newacronym{LOS}{LOS}{line of sight}
\newacronym{HDOP}{HDOP}{horizontal dilution of precision}
\newacronym{FIM}{FIM}{Fisher information matrix}
\newacronym{RMSE}{RMSE}{root-mean-square error}
\newacronym{AMR}{AMR}{autonomous mobile robot}
\newacronym{IPS}{IPS}{indoor positioning system}
\newacronym{IMU}{IMU}{inertial measurement unit}
\newacronym{SLAM}{SLAM}{simultaneous localization and mapping}
\newacronym{GG}{GG}{GroundGazer}
\newacronym{NLOS}{NLOS}{non-line-of-sight}
\newacronym{CDF}{CDF}{cumulative distribution function}
\newacronym{LRP}{LRP}{local reference point}
\newacronym{OMOPSO}{OMOPSO}{optimized multi-objective particle swarm optimization}
\newacronym{MO}{MO}{multi-objective}
\newacronym{VND}{VND}{variable number of dimensions}
\newacronym{VND-MO}{VND-MO}{variable number of dimensions, multi-objective}
\newacronym{JPDA}{JPDA}{joint probabilistic data association}
\newacronym{NN}{NN}{nearest neighbor}
\newacronym{GNN}{GNN}{global nearest neighbor}
\newacronym{MCL}{MCL}{Monte Carlo localization}
\newacronym{KLD}{KLD}{Kullback--Leibler divergence}
\newacronym{RL}{RL}{reinforcement learning}
\newacronym{pdf}{pdf}{probability density function}
\newacronym{GA}{GA}{genetic algorithm}
\glsaddall